\documentclass[10pt,twocolumn,letterpaper]{article}

\usepackage[pagenumbers]{cvpr}

\makeatletter
\@ifl@t@r\fmtversion{2020/10/01}{}{%
  \renewcommand{\LenToUnit}[1]{\strip@pt\dimexpr#1\relax}%
}
\makeatother

\usepackage{colortbl}
\usepackage{tabularx}
\definecolor{dashrow}{RGB}{235,233,249}

\newcolumntype{N}{>{\kern1.5pt}r<{\kern1.5pt}}

\newcommand{\ms}[2]{#1{\tiny$\pm$#2}}

\usepackage{listings}

\definecolor{cvprblue}{rgb}{0.21,0.49,0.74}
\usepackage[pagebackref,breaklinks,colorlinks,allcolors=cvprblue]{hyperref}

\title{DASH: A Dual-Path Harness for Zero-Shot 3D Grounding with Small VLMs}

\author{Wenting Xu$^{1}$ \quad Kanchana Thilakarathna$^{2}$ \quad Viorela Ila$^{3}$ \quad Luping Zhou$^{1}$ \quad Craig T. Jin$^{1}$\\
$^{1}$School of Electrical and Computer Engineering, The University of Sydney\\
$^{2}$School of Computer Science, The University of Sydney\\
$^{3}$Australian Centre for Field Robotics, The University of Sydney\\
{\tt\small wenting.xu@sydney.edu.au}\\[2pt]
{\small Code: \url{https://github.com/WentingXu3o3/dash}}
}
\hypersetup{pdftitle={DASH: A Dual-Path Harness for Zero-Shot 3D Grounding with Small VLMs},
  pdfauthor={Wenting Xu, Kanchana Thilakarathna, Viorela Ila, Luping Zhou, Craig T. Jin}}
\begin{document}
\maketitle
\begin{abstract}
Zero-shot 3D visual grounding finds the object that a sentence describes in a 3D scene, using a pretrained vision--language model (VLM) rather than a model trained for the task.
Our goal is to enable small VLMs that can run on local hardware to achieve competitive grounding performance, despite the substantial gap between existing systems built on these models and those using larger or closed models.
Existing systems either localize the target in a scene image, reaching any visible object but deciding within one image, or compare explicit 3D candidates, missing any target outside them; their errors therefore only partly overlap.
DASH (Dual-path Assessment and Selection Harness) runs one path for each approach with the same frozen VLM and compares the results using hypothesis adjudication, which asks the same frozen VLM to compare the original decision hypotheses against the scene images when there is disagreement.
With Qwen3.5-4B, DASH outperforms MCM-VG (230B reasoner) on ScanRefer and Z3D (235B) on Nr3D.
Using the same Qwen3-VL-2B/4B/8B backbones, it improves ScanRefer Acc@0.25 over Z3D and OTG by 4.5--8.8 points.
Scaled to Qwen3.5-27B, DASH sets a new state of the art among the compared zero-shot systems using open-weight VLMs on both benchmarks: 69.5\% Acc@0.25 on ScanRefer and 70.3\% on Nr3D.
On Nr3D this is the best result among all compared systems, open or closed; on ScanRefer it is on par with systems built on GPT-5.6 and Gemini 3.8 Flash.
The direct path and hypothesis adjudication add under 12\% to the token cost of instance grounding; with Qwen3-VL-8B, DASH uses 4\% more tokens than Z3D.
\end{abstract}

\section{Introduction}
\label{sec:intro}
\begin{figure}[t]
\centering
\includegraphics[width=\columnwidth]{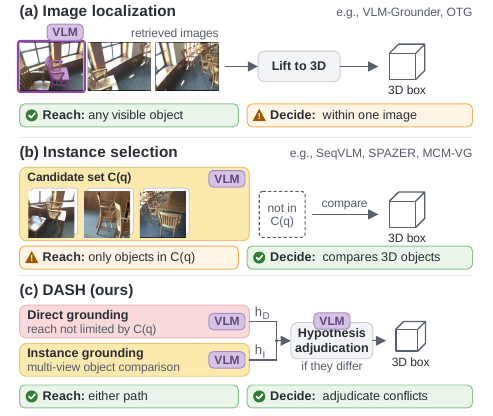}
\caption{Two grounding paradigms and DASH.
(a) Image localization~\cite{xuVLMGrounderVLMAgent2024,xu2026help} can reach any object visible in the retrieved images, but the VLM decides within one image.
(b) Instance selection~\cite{linSeqVLMProposalGuidedMultiView2025,jinSPAZERSpatialSemanticProgressive2025,yinMultipleConsistent2D3D2026} compares explicit 3D objects across views, but reaches only objects in the candidate set $\mathcal C(q)$.
(c) DASH runs one path of each kind and adjudicates between their hypotheses $h_D$ and $h_I$ when they differ.
Images are from one ScanRefer query.}
\label{fig:interfaces}
\end{figure}

3D visual grounding identifies the object in a scene that matches a natural-language description~\cite{chenScanRefer3DObject2020}.
The description may distinguish the target by its appearance, its relation to other objects, or a particular viewpoint.
Zero-shot methods use pretrained vision--language models (VLMs) with off-the-shelf segmentation and 3D tools to connect scene observations with 3D objects without grounding-specific VLM adaptation~\cite{xuVLMGrounderVLMAgent2024}.
Small VLMs, defined here as those with at most 9B parameters, can run on local hardware~\cite{yaoEfficientGPT4VLevel2025,vasuFastVLMEfficientVision2025,harnessRefSmolVLM2025} and already serve as backbones of robotic control systems~\cite{kimOpenVLAOpenSourceVisionLanguageAction2024,blackPi0VisionLanguageActionFlow2024}.
However, existing grounding systems report lower accuracy with small VLMs than with larger backbones~\cite{xu2026help,drozdovZ3DZeroShot3D2026,liSeeGroundSeeGround2025,liuViewonGraphZeroshot3D2025} (see Table~\ref{tab:reported-vlm-capacity} in the appendix).
Existing systems follow two paradigms: localizing the target in an image, and selecting among explicit 3D instances (Figure~\ref{fig:interfaces}).

The two paradigms differ in which objects they can reach and in how the VLM decides.
Image-localization methods let the VLM find the target directly in scene images, then recover its 3D extent~\cite{xuVLMGrounderVLMAgent2024,xu2026help,drozdovZ3DZeroShot3D2026}.
Their reach is not limited to a candidate list fixed before the decision, but the decision rests on a single image region, without an explicit comparison of candidate objects.
Instance-selection methods first construct explicit 3D candidates, then ask the VLM to compare them against the description across views~\cite{linSeqVLMProposalGuidedMultiView2025,jinSPAZERSpatialSemanticProgressive2025,yinMultipleConsistent2D3D2026}.
The comparison is explicit, but only objects in the candidate set can be chosen; a target missed or screened out during candidate construction is out of reach.
Because the two paradigms differ in both respects, their errors need not coincide. We therefore ask whether a small, frozen VLM can achieve more accurate grounding by generating a hypothesis from each paradigm and then comparing the two.

We introduce \emph{DASH} (Dual-path Assessment and Selection Harness), an agent harness that combines two grounding paradigms using a small, frozen VLM. The first, termed \emph{direct grounding}, localizes the target directly in scene images, while the second, termed \emph{instance grounding}, evaluates explicit 3D object candidates. Both paths use a shared \emph{object memory} that links each 3D object instance to its geometry, predicted category, and representative scene images, providing a common representation of the scene while allowing the paths to generate their hypotheses independently.

The direct path follows Observe-Then-Ground (OTG)~\cite{xu2026help}, while the instance path builds on the front end of Z3D~\cite{drozdovZ3DZeroShot3D2026}, retaining every per-view candidate rather than voting and checking the description against each candidate condition by condition. When the paths disagree, the same VLM compares their competing hypotheses and supporting rationales against scene images to select the more plausible grounding. When they agree, or only one returns a hypothesis, DASH accepts the available prediction directly.

We evaluate DASH on ScanRefer and Nr3D with eight Qwen3-VL and Qwen3.5 backbones from 2B to 32B (Tables~\ref{tab:main} and~\ref{tab:nr3d}).
With the same Qwen3-VL-2B/4B/8B backbones, DASH improves ScanRefer Acc@0.25 over Z3D and OTG by 4.5--8.8 percentage points (pps).
Against Z3D, 1.3--2.4 pps of improvement come from our instance path alone and 3.1--3.5 pps from adding the direct path.
With Qwen3.5-4B, it outperforms MCM-VG (230B reasoner) on ScanRefer and Z3D (235B) on Nr3D~\cite{yinMultipleConsistent2D3D2026,drozdovZ3DZeroShot3D2026}.
Scaled to Qwen3.5-27B, DASH sets a new state of the art among the compared zero-shot systems using open-weight VLMs on both benchmarks: 69.5\%/61.9\% on ScanRefer, on par with OTG using GPT-5.6 and Gemini 3.8 Flash, and 70.3\% on Nr3D, the best result among all compared systems.
The direct path and hypothesis adjudication add under 12\% to the total token cost of the instance grounding path.

Our main contributions are threefold:
\begin{itemize}
    \item We introduce DASH, a dual-path grounding framework that enables small, frozen VLMs to independently generate direct and instance grounding hypotheses, using hypothesis adjudication to resolve disagreements and select the final prediction.
    \item We demonstrate that DASH achieves competitive performance with substantially smaller VLMs, surpassing reported MCM-VG and Z3D-235B results using Qwen3.5-4B. DASH also outperforms Z3D and OTG in matched-backbone Qwen3-VL comparisons and establishes a new state of the art among the compared open-weight systems with Qwen3.5-27B.
    \item Through paired analyses, we show that the two grounding paths make complementary errors and that DASH successfully exploits this complementarity, recovering most of the correct predictions from both paths and outperforming instance grounding in 35 of 36 experimental runs across models from 4B to 32B.
\end{itemize}

\begin{figure*}[p]
\centering
\begin{minipage}[c][\textheight][c]{\textwidth}
\centering
\includegraphics[width=\linewidth,height=0.91\textheight,keepaspectratio]{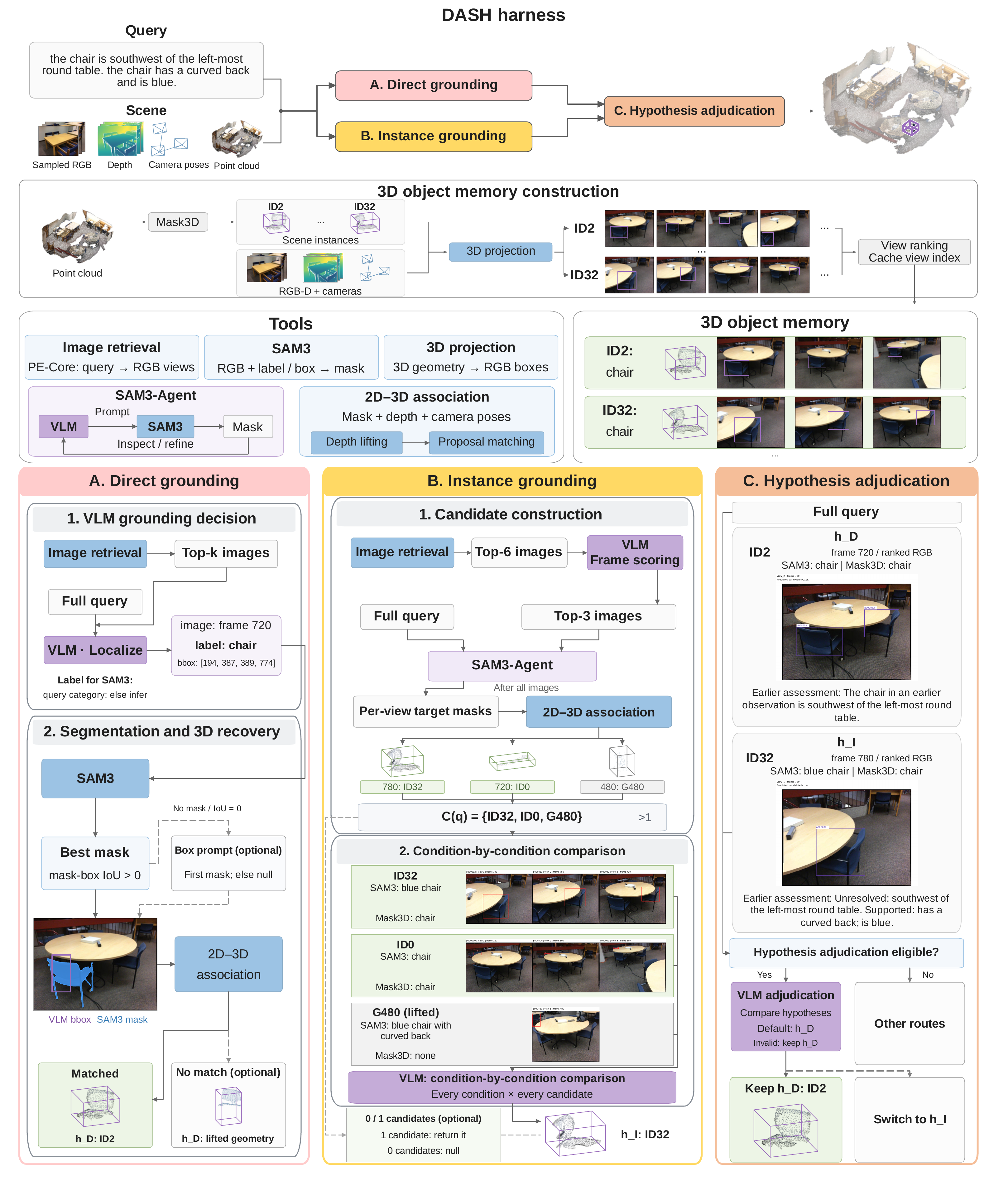}
\input{figure/method_figure2/DASH_method_figure_caption}
\label{fig:control}
\end{minipage}
\end{figure*}

\section{Related Work}
\label{sec:related}

\paragraph{Zero-shot 3D visual grounding.}
ScanRefer~\cite{chenScanRefer3DObject2020} and Nr3D~\cite{achlioptasReferIt3DNeuralListeners2020} pair descriptions with objects in reconstructed scenes.
Image-localization methods let the VLM find the target in scene images and then recover it in 3D.
VLM-Grounder~\cite{xuVLMGrounderVLMAgent2024} localizes the target in stitched images with grounding feedback before projecting it into the scene, and OTG~\cite{xu2026help} studies how the views given to the VLM affect this localization.
TAB~\cite{wang-etal-2026-think} and Z3D~\cite{drozdovZ3DZeroShot3D2026} strengthen the step from image to 3D: TAB lets a VLM agent pick a target mask in RGB-D frames and grows it into an object by tracking and geometric expansion, while Z3D has the VLM score retrieved views, segments the target with SAM3-Agent~\cite{carionSAM3Segment2025}, and votes over the 3D proposals the masks match.

Instance-selection methods instead decide among explicit 3D candidates.
SeqVLM~\cite{linSeqVLMProposalGuidedMultiView2025} filters proposals semantically and selects among them from multi-view image sequences.
SPAZER~\cite{jinSPAZERSpatialSemanticProgressive2025} shortlists objects of the target category from a scene rendering and uses additional camera images to make a selection.
MCM-VG~\cite{yinMultipleConsistent2D3D2026} repairs proposal semantics and geometry through 2D--3D mappings before comparing candidates in RGB views and bird's-eye maps, and IVSGround~\cite{chiangWhereLookMatters2026} trains an 8B view selector so that a frozen 32B VLM can eliminate candidates pairwise.

\paragraph{Agents and harnesses.}
Several zero-shot systems of both the image-localization and instance-selection methods, including VLM-Grounder, SPAZER, TAB, LLM-Grounder~\cite{yangLLMGrounderOpenVocabulary3D2023}, Agent3D-Zero~\cite{zhangAgent3DZeroAgentZeroshot2024}, and AgentGrounder~\cite{huynhAgentGrounderZeroShot3D2026}, are built as agents that sequentially choose which tools or views to use.
A harness is the software around a fixed model that supplies its tools, memory, and control flow; VISTA~\cite{hanVISTAVisualHarness2026} shows that one with a retrievable visual memory lets a general multimodal model solve long-horizon interactive tasks.
DASH is such a harness around a frozen VLM, but with a fixed control flow: it runs one path for each grounding paradigm and lets the VLM compare their answers, much as an LLM can choose between a natural-language and a program-based solution~\cite{zhao-etal-2023-automatic}.
Its direct path follows OTG~\cite{xu2026help}, which uses image localization alone.

\paragraph{Small VLMs.}
Several VLMs are designed to run on phones and laptops, including MobileVLM~\cite{chuMobileVLMFastStrong2023}, SmolVLM~\cite{harnessRefSmolVLM2025}, MiniCPM-V~\cite{yaoEfficientGPT4VLevel2025}, and FastVLM~\cite{vasuFastVLMEfficientVision2025}, and robot control models build on VLMs of similar size: OpenVLA~\cite{kimOpenVLAOpenSourceVisionLanguageAction2024} uses a 7B VLM, and $\pi_0$~\cite{blackPi0VisionLanguageActionFlow2024} starts from the 3B PaliGemma~\cite{beyerPaliGemmaVersatile3B2024}.
A grounding method that works with such VLMs can run on the same hardware as these systems. Grounding accuracy generally decreases with smaller VLMs for both paradigms. For example, refer to OTG with respect to image localization~\cite{xu2026help}, SeeGround and VoG with respect to selecting explicit 3D objects~\cite{liSeeGroundSeeGround2025,liuViewonGraphZeroshot3D2025}, and SPAZER~\cite{jinSPAZERSpatialSemanticProgressive2025} (Table~\ref{tab:reported-vlm-capacity} in the appendix).

\section{Method}
\label{sec:method}

DASH predicts an axis-aligned 3D box $\hat B$ for a natural-language description $q$ using a frozen VLM (Figure~\ref{fig:control}).
The harness runs a direct path, which localizes the target in a scene image (Section~\ref{sec:direct}), and an instance path, which selects it among 3D candidates (Section~\ref{sec:instance}); when their hypotheses $h_D$ and $h_I$ differ, hypothesis adjudication decides between them (Section~\ref{sec:review}).
Both paths use the tools (Section~\ref{sec:tools}) and object memory (Section~\ref{sec:object-memory}) belonging to the harness.

\subsection{Tools}
\label{sec:tools}
DASH receives a reconstructed scene: its point cloud and the RGB-D images used to build it, with camera intrinsics and poses.
\emph{Image retrieval.} PE-Core~\cite{bolyaPerceptionEncoderBest2025} scores the scene images by their similarity to the description and returns the highest-scoring ones; both paths start from these images.
\emph{Segmentation.} SAM~3~\cite{carionSAM3Segment2025} returns object masks in an image, given either a text prompt, such as a category name, or a box.
SAM3-Agent~\cite{carionSAM3Segment2025} runs SAM~3 in a loop in which the VLM repeatedly modifies the text prompt and checks the returned masks; the instance path uses it.
\emph{Geometry.} Three tools connect the images and the 3D scene.
Lifting turns a 2D mask into 3D points using the depth image and the camera's intrinsics and pose.
Association finds the scene instance whose points best overlap these 3D points.
Projection maps an object's 3D points into an image and keeps only the points not hidden by other surfaces; object memory and the images shown to the VLM are built with it.
View budgets are given in Section~\ref{sec:implementation} and thresholds in Appendix~\ref{app:method}.

\subsection{Object memory}
\label{sec:object-memory}
Object memory stores, for every object in the scene, an ID, a predicted category label, its 3D points and their axis-aligned 3D box, and a ranked list of scene images in which it can be seen, each with the object's 2D box in that image.
As in 3D scene graph construction~\cite{xuTBHSUHierarchical3D2025}, the objects, their points, and their labels come from a fixed set of 3D instances: Mask3D proposals~\cite{schultMask3DMaskTransformer2023} predicted from the point cloud on ScanRefer, and the annotated instances with predicted labels on Nr3D (Section~\ref{sec:benchmarks}).
The image list is built by projecting the object's points into every scene image and keeping the images in which enough of the object is visible; images that show more of the object at a larger size come first (details in Appendix~\ref{app:method}).
The ID and label are shown to the VLM, and the 3D box is the output when the object is chosen.
To show an object to the VLM, a later step takes the first few images from its list and draws its 2D box on them, because the images retrieved for the description may not show every object that has to be compared.

\subsection{Direct grounding}
\label{sec:direct}
The direct path follows Observe-Then-Ground (OTG)~\cite{xu2026help}.
In one call, the VLM reads the full description and the retrieved images, picks the image showing the target, and gives its category and 2D box.
SAM~3 segments that category and keeps the mask that best overlaps this box, or segments the box itself if none overlaps; the mask is lifted to 3D.
If association matches it to an object in object memory, $h_D$ is that object; otherwise $h_D$ is the box of the lifted points.
Details are in Appendix~\ref{app:method}.

\subsection{Instance grounding}
\label{sec:instance}
\paragraph{Candidate construction.}
We build candidates with Z3D's front end~\cite{drozdovZ3DZeroShot3D2026}: the VLM scores the retrieved views, SAM3-Agent segments the target in the highest-scoring ones, and each mask is lifted and associated with an object in object memory.
Where Z3D takes a vote over these per-view matches, DASH keeps every matched instance and every unmatched lift as a candidate, merging lifts that overlap in 3D, to form a list of potential candidates, $\mathcal C(q)$.
If there is only a single candidate, then it is returned directly as $h_I$.

\begin{table*}[t]
\centering
\small
\setlength{\tabcolsep}{2pt}
\caption{Comparison of zero-shot 3D grounding methods on ScanRefer (\%). Columns 0.25/0.50 denote Acc@0.25/Acc@0.50.}
\label{tab:main}
\begin{tabularx}{\textwidth}{lllcc*{6}{>{\raggedleft\arraybackslash}X}}
\toprule
& & & & Open- & \multicolumn{2}{c}{Unique} & \multicolumn{2}{c}{Multiple} & \multicolumn{2}{c}{Overall} \\
\cmidrule(lr){6-7}\cmidrule(lr){8-9}\cmidrule(lr){10-11}
Method & Venue & Backbone & Params. & weight & 0.25 & 0.50 & 0.25 & 0.50 & 0.25 & 0.50 \\
\midrule
\multicolumn{11}{l}{\textit{Reported baselines}} \\
VLM-Grounder~\cite{xuVLMGrounderVLMAgent2024} & CoRL'24 & GPT-4o & -- & $\times$ & 66.0 & 29.8 & 48.3 & 33.5 & 51.6 & 32.8 \\
SeeGround$^\S$~\cite{liSeeGroundSeeGround2025} & CVPR'25 & Qwen2-VL-72B & 72B & $\checkmark$ & 75.7 & 68.9 & 34.0 & 30.0 & 44.1 & 39.4 \\
SeqVLM~\cite{linSeqVLMProposalGuidedMultiView2025} & MM'25 & Doubao-1.5-vision-pro & -- & $\times$ & 77.3 & 72.7 & 47.8 & 41.3 & 55.6 & 49.6 \\
SPAZER~\cite{jinSPAZERSpatialSemanticProgressive2025} & NeurIPS'25 & GPT-4o & -- & $\times$ & 80.9 & 72.3 & 51.7 & 43.4 & 57.2 & 48.8 \\
VoG$^\S$~\cite{liuViewonGraphZeroshot3D2025} & AAAI'26 & Qwen2-VL-72B & 72B & $\checkmark$ & 78.6 & 71.5 & 34.0 & 30.4 & 44.8 & 40.3 \\
Z3D~\cite{drozdovZ3DZeroShot3D2026} & ACL'26 & Qwen3-VL & -- & $\checkmark$ & 87.9 & 81.8 & 51.7 & 44.6 & 61.2 & 54.4 \\
IVSGround$^\ddagger$~\cite{chiangWhereLookMatters2026} & ECCV'26 & Qwen3-VL-32B & 32B & $\checkmark$ & 74.5 & 68.1 & 54.2 & 49.3 & 58.0 & 52.8 \\
MCM-VG~\cite{yinMultipleConsistent2D3D2026} & arXiv'26 & Doubao-Seed-1.6 & 230B & $\times$ & 81.8 & 74.2 & 54.9 & 46.2 & 62.0 & 53.6 \\
OTG~\cite{xu2026help} & arXiv'26 & GPT-5.6 & -- & $\times$ & \ms{90.3}{0.8}$^{*}$ & \ms{83.0}{0.7}$^{*}$ & \ms{61.7}{1.7} & \ms{54.8}{1.2} & \ms{69.3}{1.4}$^{*}$ & \ms{62.2}{1.0}$^{*}$ \\
OTG~\cite{xu2026help} & arXiv'26 & Gemini 3.8 Flash & -- & $\times$ & \ms{86.1}{0.7} & \ms{80.0}{0.7} & \ms{61.8}{0.9}$^{*}$ & \ms{55.3}{0.9}$^{*}$ & \ms{68.2}{0.5} & \ms{61.8}{0.5} \\
\midrule
\multicolumn{11}{l}{\textit{2B backbones}} \\
Z3D$^\dagger$~\cite{drozdovZ3DZeroShot3D2026} & ACL'26 & Qwen3-VL-2B & 2B & $\checkmark$ & 81.8 & 75.8 & 41.8 & 38.0 & 52.4 & 48.0 \\
OTG~\cite{xu2026help} & arXiv'26 & Qwen3-VL-2B & 2B & $\checkmark$ & \ms{77.8}{3.5} & \ms{71.7}{3.5} & \ms{40.0}{4.1} & \ms{36.1}{4.0} & \ms{50.0}{3.5} & \ms{45.5}{3.4} \\
\rowcolor{dashrow}
\textbf{DASH (Ours)} & -- & Qwen3-VL-2B & 2B & $\checkmark$ & \ms{\textbf{86.4}}{1.5} & \ms{\textbf{78.8}}{0.0} & \ms{\textbf{47.6}}{2.2} & \ms{\textbf{41.7}}{2.6} & \ms{\textbf{57.9}}{2.0} & \ms{\textbf{51.5}}{1.9} \\
\midrule
\multicolumn{11}{l}{\textit{4B backbones}} \\
Z3D$^\dagger$~\cite{drozdovZ3DZeroShot3D2026} & ACL'26 & Qwen3-VL-4B & 4B & $\checkmark$ & 84.8 & 78.8 & 48.4 & 41.3 & 58.0 & 51.2 \\
OTG~\cite{xu2026help} & arXiv'26 & Qwen3-VL-4B & 4B & $\checkmark$ & \ms{81.3}{3.2} & \ms{75.3}{3.2} & \ms{46.2}{0.5} & \ms{39.9}{0.6} & \ms{55.5}{0.8} & \ms{49.2}{1.1} \\
\rowcolor{dashrow}
\textbf{DASH (Ours)} & -- & Qwen3-VL-4B & 4B & $\checkmark$ & \ms{91.9}{3.2} & \ms{82.8}{1.7} & \ms{52.0}{1.4} & \ms{44.9}{1.7} & \ms{62.5}{1.2} & \ms{54.9}{1.5} \\
\rowcolor{dashrow}
\textbf{DASH (Ours)} & -- & Qwen3.5-4B & 4B & $\checkmark$ & \ms{\textbf{92.4}}{1.5} & \ms{\textbf{85.9}}{2.3} & \ms{\textbf{55.6}}{2.1} & \ms{\textbf{49.5}}{1.6} & \ms{\textbf{65.3}}{1.2} & \ms{\textbf{59.1}}{0.6} \\
\midrule
\multicolumn{11}{l}{\textit{8B--9B backbones}} \\
Z3D$^\dagger$~\cite{drozdovZ3DZeroShot3D2026} & ACL'26 & Qwen3-VL-8B & 8B & $\checkmark$ & 83.3 & 77.3 & 50.0 & 43.5 & 58.8 & 52.4 \\
OTG~\cite{xu2026help} & arXiv'26 & Qwen3-VL-8B & 8B & $\checkmark$ & \ms{78.8}{3.0} & \ms{73.2}{3.2} & \ms{47.1}{1.3} & \ms{42.0}{2.1} & \ms{55.5}{1.2} & \ms{50.3}{1.4} \\
\rowcolor{dashrow}
\textbf{DASH (Ours)} & -- & Qwen3-VL-8B & 8B & $\checkmark$ & \ms{89.7}{2.0} & \ms{83.6}{2.0} & \ms{55.2}{0.8} & \ms{49.0}{1.4} & \ms{64.3}{0.4} & \ms{58.2}{0.8} \\
\rowcolor{dashrow}
\textbf{DASH (Ours)} & -- & Qwen3.5-9B & 9B & $\checkmark$ & \ms{\textbf{89.9}}{1.7} & \ms{\textbf{83.8}}{1.7} & \ms{\textbf{57.8}}{2.1} & \ms{\textbf{50.5}}{1.9} & \ms{\textbf{66.3}}{2.0} & \ms{\textbf{59.3}}{1.8} \\
\midrule
\multicolumn{11}{l}{\textit{27B--32B backbones}} \\
OTG~\cite{xu2026help} & arXiv'26 & Qwen3-VL-32B & 32B & $\checkmark$ & \ms{86.4}{4.5} & \ms{80.3}{4.5} & \ms{51.4}{2.5} & \ms{46.2}{2.2} & \ms{60.7}{2.7} & \ms{55.2}{2.4} \\
\rowcolor{dashrow}
\textbf{DASH (Ours)} & -- & Qwen3-VL-30B-A3B & 30B & $\checkmark$ & 90.9 & 83.3 & 53.8 & 48.9 & 63.6 & 58.0 \\
\rowcolor{dashrow}
\textbf{DASH (Ours)} & -- & Qwen3-VL-32B & 32B & $\checkmark$ & \textbf{92.4} & \textbf{84.8} & 58.2 & 51.6 & 67.2 & 60.4 \\
\rowcolor{dashrow}
\textbf{DASH (Ours)} & -- & Qwen3.5-27B & 27B & $\checkmark$ & \ms{91.4}{0.9} & \ms{83.8}{0.9} & \ms{\textbf{61.6}}{1.1} & \ms{\textbf{54.0}}{1.1} & \ms{\textbf{69.5}}{0.6} & \ms{\textbf{61.9}}{0.6} \\
\bottomrule
\end{tabularx}
\par\smallskip
\begin{minipage}{\textwidth}
\footnotesize
\textit{Notes.} DASH rows with deviations give the mean $\pm$ sample standard deviation over three runs (five for Qwen3-VL-8B).
DASH rows without a deviation and our Z3D reproductions use one run.
Other baseline values are as reported by their sources.
Open-weight indicates publicly available VLM weights.
Bold: per-column best within each size group; $^{*}$: best among closed VLMs (ties included).
$\S$: full validation.
$\dagger$: our reproduction.
$\ddagger$: trained 8B selector with frozen 32B reasoner.
TAB~\cite{wang-etal-2026-think} and TDVR~\cite{duTDVRJointText2026}: see Appendix~\ref{app:scope}.
\end{minipage}
\end{table*}

\begin{table*}[t]
\centering
\setlength{\tabcolsep}{4pt}
\caption{Comparison of zero-shot 3D grounding methods on Nr3D without ground-truth object class labels (\%).}
\label{tab:nr3d}
\begin{tabularx}{\textwidth}{lllc*{5}{>{\raggedleft\arraybackslash}X}}
\toprule
Method & Venue & Backbone & Params. & Easy & Hard & Dep. & Indep. & Overall \\
\midrule
\multicolumn{9}{l}{\textit{Closed VLM backbones}} \\
VLM-Grounder~\cite{xuVLMGrounderVLMAgent2024} & CoRL'24 & GPT-4o & -- & 55.2 & 39.5 & 45.8 & 49.4 & 48.0 \\
SeqVLM~\cite{linSeqVLMProposalGuidedMultiView2025} & MM'25 & Doubao-1.5-vision-pro & -- & 58.1 & 47.4 & 51.0 & 54.5 & 53.2 \\
SPAZER~\cite{jinSPAZERSpatialSemanticProgressive2025} & NeurIPS'25 & GPT-4o & -- & 68.0$^{*}$ & 58.8$^{*}$ & 59.9$^{*}$ & 66.2$^{*}$ & 63.8$^{*}$ \\
MCM-VG~\cite{yinMultipleConsistent2D3D2026} & arXiv'26 & Doubao-Seed-1.6 & 230B & 59.6 & 54.4 & 54.2 & 59.1 & 57.2 \\
\midrule
\multicolumn{9}{l}{\textit{Open-weight VLM backbones}} \\
SeeGround$^\P$~\cite{liSeeGroundSeeGround2025} & CVPR'25 & Qwen2-VL-72B & 72B & 51.5 & 37.7 & 44.8 & 45.5 & 45.2 \\
SPAZER~\cite{jinSPAZERSpatialSemanticProgressive2025} & NeurIPS'25 & Qwen2.5-VL-72B & 72B & 60.3 & 50.9 & 54.2 & 57.1 & 56.0 \\
Z3D~\cite{drozdovZ3DZeroShot3D2026} & ACL'26 & Qwen2.5-VL-72B & 72B & 66.9 & 44.7 & 58.3 & 55.8 & 56.8 \\
Z3D~\cite{drozdovZ3DZeroShot3D2026} & ACL'26 & Qwen3-VL-8B & 8B & 59.6 & 47.4 & 54.2 & 53.9 & 54.0 \\
Z3D~\cite{drozdovZ3DZeroShot3D2026} & ACL'26 & Qwen3-VL-30B & 30B & 66.2 & 47.4 & 57.3 & 57.8 & 57.6 \\
Z3D~\cite{drozdovZ3DZeroShot3D2026} & ACL'26 & Qwen3-VL-235B & 235B & 68.4 & 47.4 & 58.3 & 59.1 & 58.8 \\
IVSGround$^\ddagger$~\cite{chiangWhereLookMatters2026} & ECCV'26 & Qwen3-VL-32B & 32B & 73.5 & 57.0 & 62.5 & 67.9 & 66.0 \\
\midrule
\rowcolor{dashrow}
\textbf{DASH (Ours)} & -- & Qwen3-VL-2B & 2B & \ms{61.0}{1.9} & \ms{40.1}{3.1} & \ms{45.5}{0.6} & \ms{55.2}{1.3} & \ms{51.5}{1.0} \\
\rowcolor{dashrow}
\textbf{DASH (Ours)} & -- & Qwen3-VL-4B & 4B & \ms{71.1}{2.4} & \ms{46.5}{2.6} & \ms{52.4}{1.6} & \ms{64.5}{2.3} & \ms{59.9}{1.9} \\
\rowcolor{dashrow}
\textbf{DASH (Ours)} & -- & Qwen3.5-4B & 4B & \ms{73.5}{3.2} & \ms{49.7}{2.2} & \ms{56.2}{1.0} & \ms{66.7}{0.7} & \ms{62.7}{0.8} \\
\rowcolor{dashrow}
\textbf{DASH (Ours)} & -- & Qwen3-VL-8B & 8B & \ms{70.8}{1.5} & \ms{46.8}{1.3} & \ms{48.6}{1.6} & \ms{66.9}{1.1} & \ms{59.9}{1.2} \\
\rowcolor{dashrow}
\textbf{DASH (Ours)} & -- & Qwen3.5-9B & 9B & \ms{73.5}{1.5} & \ms{53.8}{0.5} & \ms{58.3}{1.0} & \ms{68.4}{0.4} & \ms{64.5}{0.6} \\
\rowcolor{dashrow}
\textbf{DASH (Ours)} & -- & Qwen3-VL-30B-A3B & 30B & 76.5 & 47.4 & 55.2 & 68.2 & 63.2 \\
\rowcolor{dashrow}
\textbf{DASH (Ours)} & -- & Qwen3-VL-32B & 32B & 77.9 & 54.4 & 57.3 & \textbf{73.4} & 67.2 \\
\rowcolor{dashrow}
\textbf{DASH (Ours)} & -- & Qwen3.5-27B & 27B & \ms{\textbf{80.9}}{0.7} & \ms{\textbf{57.6}}{2.2} & \ms{\textbf{65.3}}{1.2} & \ms{\textbf{73.4}}{0.6} & \ms{\textbf{70.3}}{0.8} \\
\bottomrule
\end{tabularx}
\par\smallskip
\begin{minipage}{\textwidth}
\footnotesize
\textit{Notes.} DASH rows with deviations give the mean $\pm$ sample standard deviation over three runs; DASH rows without a deviation use one run.
Other baseline values are as reported by their sources.
Bold: per-column best among open-weight VLMs; $^{*}$: best among closed VLMs (ties included).
$^\P$: 250-query result reported by Z3D~\cite{drozdovZ3DZeroShot3D2026}.
$\ddagger$: trained 8B selector with frozen 32B reasoner; its view-mixing configuration reports 68.8\% Overall using two learned and three visibility-ranked views (Figure~3 in~\cite{chiangWhereLookMatters2026}).
TAB~\cite{wang-etal-2026-think}: see Appendix~\ref{app:scope}.
--: unreported.
\end{minipage}
\end{table*}

\paragraph{Condition-by-condition comparison.}
When several candidates remain, each is shown to the VLM with its predicted labels in up to three images with its 2D box drawn.
In a single call, the VLM extracts the description's conditions, marks every condition for every candidate as \emph{supported}, \emph{contradicted}, or \emph{unknown}, and selects one candidate, listing the conditions it could not resolve.
A condition the images cannot show is marked unknown, not contradicted.
The selected candidate is $h_I$; the direct path's hypothesis is not shown at this stage.

\subsection{Hypothesis adjudication}
\label{sec:review}
Hypothesis adjudication runs only when the two paths return different objects; otherwise DASH returns the available hypothesis (routing rules in Appendix~\ref{app:method}).
For each hypothesis, DASH takes its highest-ranked view and draws the boxes and IDs of the two objects visible in it.
The VLM receives these two images, each object's ID and predicted labels, and a short summary of each path's own assessment.
It is asked to verify the summaries against the images, focusing on the condition that distinguishes the two objects.
DASH uses what we refer to as \emph{direct-primary review}: $h_D$ is kept unless the images clearly show that $h_I$ better matches the full description (Section~\ref{sec:ablations} compares instance-primary review and symmetric selection).

\section{Experiments}
\label{sec:experiments}

\subsection{Benchmarks and evaluation metrics}
\label{sec:benchmarks}
\paragraph{Benchmarks.}
We evaluate DASH on ScanRefer and Nr3D, both built on ScanNet~\cite{daiScanNetRichlyAnnotated3D2017}.
ScanRefer~\cite{chenScanRefer3DObject2020} evaluates 3D bounding-box localization; Unique and Multiple denote targets without and with same-category distractors, respectively.
Nr3D~\cite{achlioptasReferIt3DNeuralListeners2020} evaluates selection among annotated scene instances.
Easy and Hard denote queries with one and multiple same-category distractors, respectively; Dep. and Indep. distinguish descriptions that require a particular viewpoint from those that do not.

\paragraph{Evaluation protocol.}
Following VLM-Grounder~\cite{xuVLMGrounderVLMAgent2024}, we use its 250-query subsets of ScanRefer and Nr3D.
The ScanRefer subset spans 115 scenes and contains 66 Unique and 184 Multiple queries, following the partition used by SeqVLM and Z3D~\cite{linSeqVLMProposalGuidedMultiView2025,drozdovZ3DZeroShot3D2026}.
The Nr3D subset spans 99 scenes, with 136 Easy and 114 Hard queries, and 96 view-dependent and 154 view-independent queries.
For Nr3D, we use annotated object instances as candidates and assign them category labels from Mask3D predictions.
We also evaluate Qwen3-VL-8B on 2,000 uniformly sampled validation queries outside the ScanRefer subset, covering 141 scenes.

\paragraph{Evaluation metrics.}
Acc@0.25 and Acc@0.50 measure the percentage of queries whose predicted axis-aligned 3D box has an IoU of at least 0.25 and 0.50 with the ground-truth box, respectively.
Results are reported for Unique, Multiple, and Overall.
For Nr3D, we report instance-selection accuracy: a prediction is correct only when its selected instance ID matches the target ID.
Unavailable predictions count as incorrect in both benchmarks.

\paragraph{Comparisons.}
We compare DASH with prior 3D grounding methods across VLM sizes on ScanRefer and Nr3D (Tables~\ref{tab:main} and~\ref{tab:nr3d}).
On ScanRefer, Z3D~\cite{drozdovZ3DZeroShot3D2026} and OTG~\cite{xu2026help} provide comparisons using the same Qwen3-VL 2B, 4B, and 8B backbones as DASH.
We reproduce Z3D using its official implementation and settings; the remaining baseline results are taken from their papers.

\subsection{Implementation details}
\label{sec:implementation}
We use the Thinking variants of Qwen3-VL (2B, 4B, 8B, 30B-A3B, 32B)~\cite{baiQwen3VLTechnicalReport2025} and Qwen3.5-4B/9B/27B in thinking mode~\cite{qwen3.5}, with one frozen backbone for every VLM call of a configuration.
Following OTG~\cite{xu2026help}, the direct path uses the Top-3 retrieved images at 2B/4B and Top-6 for larger backbones; following Z3D~\cite{drozdovZ3DZeroShot3D2026}, the instance path scores the Top-6 and keeps up to three for SAM3-Agent.
Retrieval, proposals, decoding, and hardware are given in Appendices~\ref{app:scope} and~\ref{app:method}.

\subsection{ScanRefer grounding accuracy}
With Qwen3-VL-2B/4B/8B, DASH's mean performances exceed Z3D using the same backbone by 4.5--5.5 percentage points (pps) at IoU~0.25 and 3.5--5.8 pps at IoU~0.50, and OTG's three-run means by 7.0--8.8 and 5.7--7.9 pps.
DASH's instance path alone is 1.3--2.4 pps above Z3D at IoU~0.25, and combining the two paths adds 3.1--3.5 pps.
Qwen3-VL-4B (62.5\%/54.9\%) matches MCM-VG, and Qwen3-VL-8B exceeds OTG's 32B means (60.7\%/55.2\%).

With Qwen3.5-4B, DASH's three-run mean Acc@0.25/Acc@0.50 is 65.3\%/59.1\%, exceeding MCM-VG's 62.0\%/53.6\% with a 230B final reasoner by 3.3/5.5 pps (Table~\ref{tab:main}).

With Qwen3-VL-32B, DASH reaches 67.2\%/60.4\% (one run).
Qwen3.5-9B and 27B reach 66.3\%/59.3\% and 69.5\%/61.9\%.
The 27B means are on par with OTG's GPT-5.6 and Gemini 3.8 Flash results (69.3\%/62.2\% and 68.2\%/61.8\%).

\paragraph{Held-out queries.}
We evaluate the same Qwen3-VL-8B configuration on 2,000 further ScanRefer validation queries.
DASH reaches 61.50\%/55.35\% Acc@0.25/Acc@0.50, against 58.75\%/52.60\% for instance grounding and 52.25\%/47.15\% for direct grounding: a 2.75-percentage-point gain at both thresholds, close to the 3.1/3.4 percentage points on the subset.
At IoU~0.50, DASH corrects 113 instance errors and loses 58 correct instance hypotheses, a net gain of 55 queries.

\subsection{Nr3D instance selection}
With Qwen3.5-4B, DASH's three-run mean accuracy is 62.7\%, 3.9 percentage points above Z3D's reported 58.8\% with a 235B backbone (Table~\ref{tab:nr3d}).
Qwen3-VL-4B and 8B both average 59.9\%, comparable to Z3D-235B.
The 8B mean is 5.9 points above Z3D's reported 8B result.
With larger backbones, DASH reaches 63.2\% at 30B-A3B against Z3D's 57.6\%.
Qwen3.5-27B reaches 70.3\%, above IVSGround (66.0\%), which trains a view selector, and SPAZER with GPT-4o (63.8\%).

\begin{figure*}[t]
\centering
\includegraphics[width=\textwidth]{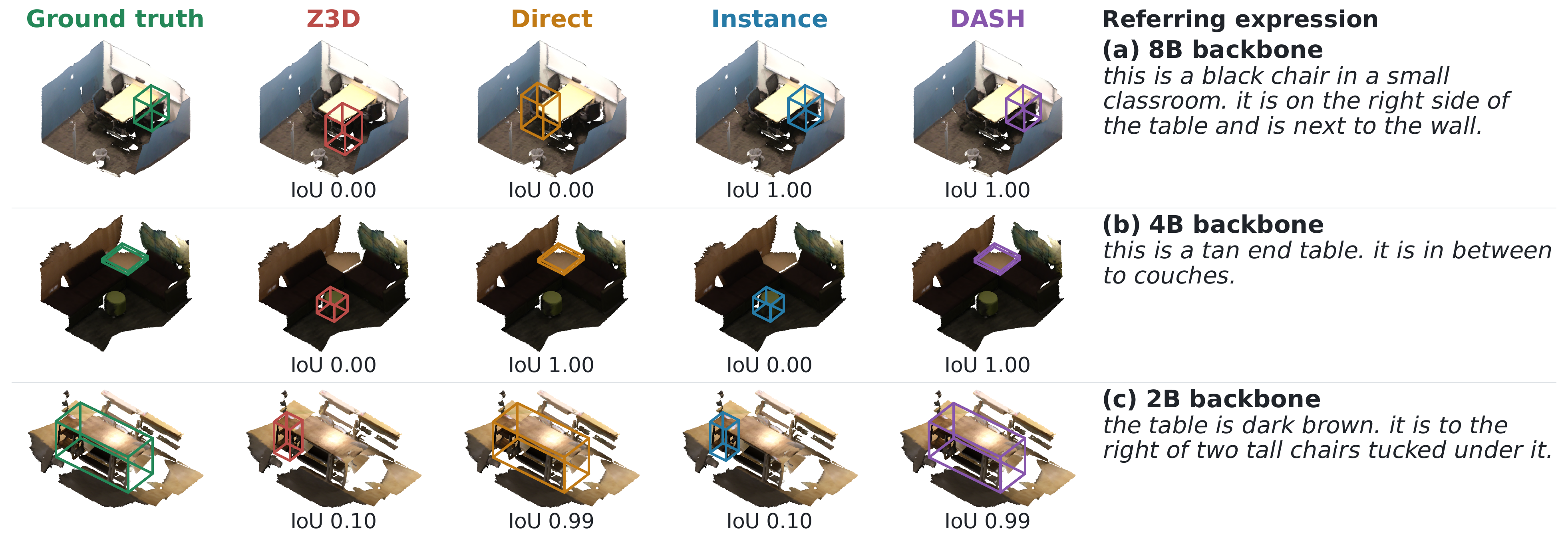}
\caption{\textbf{Qualitative results on ScanRefer.}
Boxes are overlaid on axis-aligned ScanNet meshes; values are 3D IoU.
All methods use Qwen3-VL Thinking backbones: 8B in (a), 4B in (b), and 2B in (c).
Z3D results are the reproductions in Table~\ref{tab:main}.
More cases are shown in Figure~\ref{fig:qualitative-full}.}
\label{fig:qualitative}
\end{figure*}

\begin{table}[t]
\centering
\small
\caption{Path, selection-baseline, and adjudication ablations (Qwen3-VL-8B, ScanRefer, \%; five-run means $\pm$ sample SD). Instance-first fallback uses direct for missing instance answers, without another VLM call.}
\label{tab:ablation}
\begin{tabular}{@{}lrr@{}}
\toprule
Configuration & Acc@0.25 & Acc@0.50 \\
\midrule
Direct grounding & $54.2 \pm 1.6$ & $49.1 \pm 0.8$ \\
Instance grounding & $61.2 \pm 1.0$ & $54.7 \pm 1.0$ \\
\midrule
Instance first, direct fallback & $62.2 \pm 1.1$ & $55.6 \pm 1.1$ \\
\midrule
Instance-primary & $64.2 \pm 1.5$ & $57.8 \pm 1.4$ \\
Symmetric selection & $63.8 \pm 1.8$ & $57.5 \pm 1.6$ \\
Direct-primary (DASH) & $64.3 \pm 0.4$ & $58.2 \pm 0.8$ \\
\bottomrule
\end{tabular}
\end{table}

\begin{table}[t]
\centering
\small
\caption{Queries that only the direct path answers correctly (ScanRefer, IoU~0.50, Qwen3-VL-8B; means per run over five runs), split by candidate coverage and selection outcome.
Candidate coverage requires at least one candidate box to reach IoU~0.50 with the target.}
\label{tab:preliminary-repairs}
\begin{tabular}{@{}lrr@{}}
\toprule
Instance-path failure & Queries & DASH correct \\
\midrule
Target not in candidates & 7.0 & 6.2 \\
\addlinespace
\shortstack[l]{In candidates,\\wrong one selected} & 7.8 & 6.0 \\
\addlinespace
\shortstack[l]{In candidates,\\no valid answer} & 1.6 & 1.6 \\
\midrule
Total & 16.4 & 13.8 \\
\bottomrule
\end{tabular}
\end{table}

\begin{table}[ht]
\centering
\small
\setlength{\tabcolsep}{2pt}
\caption{Accuracy of instance grounding, DASH, and the either-path oracle (\%). The oracle counts a query as correct when either path is correct. Values are means over runs; ScanRefer uses IoU~0.50.}
\label{tab:path-oracle}
\begin{tabular}{@{}lrrrrrr@{}}
\toprule
& \multicolumn{3}{c}{ScanRefer} & \multicolumn{3}{c}{Nr3D} \\
\cmidrule(lr){2-4}\cmidrule(l){5-7}
Backbone & Instance & DASH & Oracle & Instance & DASH & Oracle \\
\midrule
Qwen3-VL-2B & 48.4 & 51.5 & 56.7 & 51.9 & 51.5 & 59.9 \\
Qwen3-VL-4B & 52.1 & 54.9 & 60.3 & 58.1 & 59.9 & 65.7 \\
Qwen3-VL-8B & 54.7 & 58.2 & 61.3 & 55.6 & 59.9 & 64.5 \\
Qwen3.5-4B & 56.0 & 59.1 & 62.1 & 61.3 & 62.7 & 67.1 \\
Qwen3.5-9B & 57.3 & 59.3 & 60.9 & 62.5 & 64.5 & 67.3 \\
Qwen3.5-27B & 59.5 & 61.9 & 64.5 & 66.1 & 70.3 & 73.9 \\
\bottomrule
\end{tabular}
\end{table}

\subsection{Path and hypothesis adjudication ablations}
\label{sec:ablations}
The different hypothesis adjudication variants in Table~\ref{tab:ablation} start from the same two hypotheses and the same images; what differs is the adjudication prompt, the image order, and the `default' hypothesis.

\paragraph{Path ablations.}
From 4B to 32B, DASH improves on instance grounding in 35 of 36 runs, by 2.9/2.8 percentage points on ScanRefer (Acc@0.25/Acc@0.50) and 2.7 points on Nr3D on average.
With Qwen3-VL-2B, it gains 3.5/3.1 points on ScanRefer and is on par on Nr3D (51.5\% vs.\ 51.9\%).
DASH improves on its direct path in every run.

\paragraph{How the two paths help each other.}
\label{sec:preliminary}
At 8B on ScanRefer (IoU~0.50), direct grounding trails instance grounding (49.1\% versus 54.7\%), yet DASH reaches 58.2\%.
Over five runs, DASH recovers 13.8 of 16.4 direct-only and 25.2 of 30.4 instance-only correct hypotheses per run, losing 5.2 correct instance hypotheses; Nr3D shows the same pattern at 8B (Appendix~\ref{app:five-seed-candidate-coverage}).
The weaker path thus adds $13.8-5.2=8.6$ correct queries out of 250, a 3.4-point gain over instance grounding.

The direct path helps in two ways: in 7.0 of the 16.4 direct-only queries (Table~\ref{tab:preliminary-repairs}), no instance candidate matched the target (DASH recovers 6.2); in 7.8, the target was a candidate but the comparison chose another object (DASH recovers 6.0).
Conversely, in 13.8 of the 30.4 instance-only queries, the direct path boxed another object of the target's class.
Adjudication does more than provide a fallback when one path fails. With adjudication, DASH improves performance over using only the instance hypothesis on each of the six repeated backbones, by 10--21 percentage points when exactly one path is correct (83\% versus 65\% at 8B); on Nr3D this holds for all but Qwen3-VL-2B (Table~\ref{tab:complementarity}).
At 8B, DASH thus recovers about half of the gain available up to an either-path oracle (61.3\%; Table~\ref{tab:path-oracle}).

\paragraph{Selection baselines.}
To test whether the gain comes from adjudication or merely from having a second answer, we compare DASH with two rules that make no extra VLM call.
\emph{Instance-first fallback} returns the instance hypothesis and uses the direct one only when the instance path returns none; over five Qwen3-VL-8B runs on ScanRefer it reaches 62.2\%/55.6\% Acc@0.25/Acc@0.50, 2.2/2.6 points below DASH, and DASH exceeds it on ScanRefer for all eight backbones and on Nr3D for six of eight (Table~\ref{tab:selection-rules}).
Picking one of the two hypotheses at random gives an expected 58.7\%/52.9\%, below instance grounding alone (61.2\%/54.7\%).

\paragraph{Adjudication strategies.}
\emph{Instance-primary} review swaps the two roles, and \emph{symmetric selection} asks the VLM to choose without a default.
All three improve on instance grounding in the 8B ScanRefer comparison (Table~\ref{tab:ablation}).
We select direct-primary on Qwen3-VL-8B ScanRefer, where it has the highest mean and lowest variance, and keep it fixed for every other backbone and for Nr3D.
The 2,000 held-out queries give the same ordering of the three variants.

\paragraph{Inference cost.}
Per Qwen3-VL-8B ScanRefer query, direct, instance, and adjudication use 1, 16.4, and 0.30 calls and 11.6k, 174.5k, and 2.4k tokens, respectively (Table~\ref{tab:costs}).
DASH totals 188.4k tokens, 8.0\% above instance-only and 4\% above our Z3D$^\dagger$ run (180.4k); adjudication accounts for 1.3\%.
Across the eight backbones and both benchmarks, DASH adds 4.5--11.7\% tokens; adjudication runs on 11--42\% of queries and uses at most 1.5\% of the total.

\subsection{Qualitative results}
\label{sec:qualitative}
In Figure~\ref{fig:qualitative}, DASH keeps the correct instance hypothesis in (a), where the direct path and Z3D miss the target, and recovers the correct direct hypothesis in (b) and (c), where the instance path and Z3D miss it.
Figure~\ref{fig:qualitative-full} shows six cases, including one adjudication error.

\section{Limitations}
\label{sec:limitations}
DASH inherits the cost of its instance path, which accounts for 93\% of the tokens with Qwen3-VL-8B.
Adjudication can only choose between the two hypotheses: on ScanRefer with Qwen3-VL-8B, both paths are wrong for 39\% of queries, and DASH recovers about half of the gap between instance grounding and an either-path oracle.
The benefit also shrinks for the smallest models: with Qwen3-VL-2B, DASH improves ScanRefer but not Nr3D.

\section{Conclusion}
\label{sec:conclusion}
We presented DASH, a harness that runs direct image localization and 3D instance selection with a single frozen VLM and adjudicates their disagreements against scene images.
The two paths fail on different queries, so even the weaker one contributes correct hypotheses the stronger one misses.
With a 4B model, DASH outperforms systems built on 230B-class models.
Scaled to a 27B model, it sets a new state of the art among the compared open-weight zero-shot systems on both benchmarks.
The direct path and adjudication add under 12\% to the token cost of instance grounding.

\section*{LLM Usage Statement}
Tools: OpenAI Codex and ChatGPT; Anthropic Claude Code and Claude.
Text, related work, code, experiments, and figures: Generate (the authors reviewed, edited, or approved tool-generated work).
Ideation: Assist (editing or refining author-produced content).
The full manuscript was given to ChatGPT and Claude to obtain reviewer-style feedback.
No LLM was used for data.
Qwen3-VL and Qwen3.5 are the VLMs studied in this paper.
The authors take full responsibility for all submitted content.

{
    \small
    \bibliographystyle{ieeenat_fullname}
    \bibliography{main}
}

\clearpage
\appendix
\section{Experimental details}
\label{app:scope}
This appendix provides the experimental details, additional results, DASH implementation details, an analysis of hypothesis complementarity, and the two core system prompts.

\begin{table*}[tp]
\centering
\footnotesize
\setlength{\tabcolsep}{3pt}
\caption{Language-model cost per query and wall-clock time per 250-query run. Values are means over the runs of each backbone (Appendix~\ref{app:scope}). Token counts are in thousands.}
\label{tab:costs}
\begin{tabular*}{\textwidth}{@{\extracolsep{\fill}}lrrrrrrrrr@{}}
\toprule
& \multicolumn{3}{c}{Number of calls per query} & \multicolumn{4}{c}{Number of tokens per query (thousands)} & Extra tokens & Wall-clock time \\
\cmidrule(lr){2-4}\cmidrule(lr){5-8}
Backbone & Direct & Instance & Adjudication & Direct & Instance & Adjudication & Total & over Instance (\%) & per run (h) \\
\midrule
\multicolumn{10}{l}{\textit{ScanRefer}} \\
Qwen3-VL-2B & 1.00 & 18.1 & 0.36 & 7.6 & 225.1 & 2.6 & 235.3 & 4.5 & 3.6 \\
Qwen3-VL-4B & 1.00 & 13.7 & 0.31 & 7.5 & 146.8 & 2.0 & 156.2 & 6.4 & 2.2 \\
Qwen3-VL-8B & 1.00 & 16.4 & 0.30 & 11.6 & 174.5 & 2.4 & 188.4 & 8.0 & 3.3 \\
Qwen3-VL-30B-A3B & 1.00 & 13.0 & 0.28 & 9.8 & 121.8 & 1.3 & 132.9 & 9.1 & 1.7 \\
Qwen3-VL-32B (FP8) & 1.00 & 13.0 & 0.28 & 10.2 & 127.0 & 1.9 & 139.1 & 9.6 & 3.9 \\
Qwen3.5-4B & 1.00 & 14.2 & 0.21 & 8.8 & 175.1 & 1.0 & 184.8 & 5.6 & 2.5 \\
Qwen3.5-9B & 1.00 & 14.1 & 0.11 & 16.9 & 156.2 & 0.6 & 173.6 & 11.2 & 2.4 \\
Qwen3.5-27B (FP8) & 1.00 & 13.8 & 0.19 & 13.8 & 159.7 & 1.0 & 174.5 & 9.3 & 5.8 \\
\midrule
\multicolumn{10}{l}{\textit{Nr3D}} \\
Qwen3-VL-2B & 1.00 & 16.5 & 0.42 & 7.7 & 197.4 & 3.2 & 208.3 & 5.5 & 3.3 \\
Qwen3-VL-4B & 1.00 & 12.6 & 0.32 & 7.5 & 127.8 & 2.0 & 137.3 & 7.5 & 2.1 \\
Qwen3-VL-8B & 1.00 & 14.5 & 0.31 & 11.6 & 147.6 & 2.4 & 161.6 & 9.5 & 2.9 \\
Qwen3-VL-30B-A3B & 1.00 & 12.1 & 0.26 & 10.0 & 108.6 & 1.0 & 119.5 & 10.0 & 1.4 \\
Qwen3-VL-32B (FP8) & 1.00 & 12.3 & 0.30 & 10.3 & 114.2 & 1.8 & 126.3 & 10.6 & 3.4 \\
Qwen3.5-4B & 1.00 & 14.2 & 0.27 & 9.6 & 177.6 & 1.3 & 188.5 & 6.1 & 2.7 \\
Qwen3.5-9B & 1.00 & 14.2 & 0.16 & 18.2 & 162.4 & 0.8 & 181.3 & 11.7 & 2.7 \\
Qwen3.5-27B (FP8) & 1.00 & 13.7 & 0.24 & 14.2 & 160.3 & 1.1 & 175.5 & 9.5 & 6.2 \\
\bottomrule
\end{tabular*}
\par\smallskip
\begin{minipage}{\textwidth}
\footnotesize
\textit{Notes.} Tokens are prompt plus completion tokens. Direct and Instance are the two grounding paths, and Adjudication is DASH's direct-primary review. Instance includes view scoring, SAM3-Agent, and condition-by-condition comparison. Adjudication uses one call on each query it runs on, so its calls per query equal the fraction of adjudicated queries. Total sums the three; the extra tokens are the percentage by which Total exceeds Instance. Totals use unrounded counts. Wall-clock time includes the two other adjudication strategies. Each run processes up to 32 queries in parallel, except seeds 1--2 of Qwen3.5-4B/9B, which process up to 64.
\end{minipage}
\end{table*}

\begin{table*}[t]
\centering
\setlength{\tabcolsep}{3pt}
\caption{Grounding accuracy (\%) across VLM backbones and model sizes. Parameter counts and accuracies follow the same order within each row; -- denotes an undisclosed parameter count. ScanRefer uses Acc@0.50, while Nr3D uses instance-selection accuracy. OTG uses Top-3 at 2B/4B and Top-6 at 8B/32B. $\ddagger$: SeeGround's 2B result is reported by VoG~\cite{liuViewonGraphZeroshot3D2025}. SeeGround's Qwen2-VL-7B and InternVL2 results are from Table 8 of its arXiv v2. $\ast$: SPAZER's stage-wise ablation (its Table 12) varies only the final reasoner; view selection and anchor filtering retain GPT-4o.}
\label{tab:reported-vlm-capacity}
\footnotesize
\begin{tabular*}{\textwidth}{@{\extracolsep{\fill}}llllcr@{}}
\toprule
Method & Venue & Benchmark & Backbone & Parameters & Accuracy (\%) \\
\midrule
OTG~\cite{xu2026help} & arXiv'26 & ScanRefer & Qwen3-VL & 2B / 4B / 8B / 32B & $45.5\pm3.4$ / $49.2\pm1.1$ / $50.3\pm1.4$ / $55.2\pm2.4$ \\
SeeGround~\cite{liSeeGroundSeeGround2025} & CVPR'25 & ScanRefer & Qwen2-VL & 2B$^\ddagger$ / 72B & 27.2 / 39.4 \\
VoG~\cite{liuViewonGraphZeroshot3D2025} & AAAI'26 & ScanRefer & Qwen2-VL & 2B / 72B & 31.9 / 40.3 \\
\midrule
SeeGround~\cite{liSeeGroundSeeGround2025} & CVPR'25 & Nr3D & Qwen2-VL & 7B / 72B & 33.3 / 46.1 \\
SeeGround~\cite{liSeeGroundSeeGround2025} & CVPR'25 & Nr3D & InternVL2 & 8B / 26B & 34.3 / 38.0 \\
Z3D~\cite{drozdovZ3DZeroShot3D2026} & ACL'26 & Nr3D & Qwen3-VL & 8B / 30B / 235B & 54.0 / 57.6 / 58.8 \\
SPAZER$^\ast$~\cite{jinSPAZERSpatialSemanticProgressive2025} & NeurIPS'25 & Nr3D & GPT-4o-mini / GPT-4o & -- & 50.4 / 63.8 \\
\bottomrule
\end{tabular*}
\end{table*}

\paragraph{Backbones and generation.}
For each configuration, we use the same frozen VLM backbone at every stage: Qwen3-VL-Thinking~\cite{baiQwen3VLTechnicalReport2025} or Qwen3.5 with thinking enabled~\cite{qwen3.5}.
Qwen3-VL-32B and Qwen3.5-27B use FP8 checkpoints; all other backbones use BF16.
The maximum context length is 262,144 tokens, except for Qwen3-VL-30B-A3B and Qwen3-VL-32B, which use 65,536 tokens.
All models have a maximum output length of 20,480 tokens per call.
For Qwen3-VL, the temperature is $1.0$ for 2B/4B/8B and $0.8$ for 30B-A3B/32B; for Qwen3.5, it is $0.6$.
Both model families use top-$p$ $0.95$, top-$k$ $20$, and a repetition penalty of $1.0$.
These sampling settings are the checkpoint defaults for Qwen3-VL and are explicitly configured as serving defaults for Qwen3.5.
Direct-grounding requests inherit the serving defaults, while all other stages pass the sampling parameters explicitly.
We run DASH on a single NVIDIA RTX PRO 6000 Blackwell Max-Q GPU (96\,GB), using vLLM 0.25.1 to serve the VLM alongside SAM~3.
Inference costs are reported in Table~\ref{tab:costs}.

\paragraph{Runs and seeds.}
On ScanRefer, Qwen3-VL-2B/4B and Qwen3.5-4B/9B/27B are evaluated with seeds 0--2, while Qwen3-VL-8B uses seeds 0--4.
All these backbones use seeds 0--2 on Nr3D.
Qwen3-VL-30B-A3B and Qwen3-VL-32B use seed 0, as do the evaluations on the 2,000 additional ScanRefer queries and on the full validation set.
Each SAM3-Agent call uses its own seed, derived from the run seed; all other VLM requests use the run seed itself.
Within each configuration, all runs use the same evaluation subset.
For configurations with repeated runs, we report the mean and sample standard deviation across seeds.
The five Qwen3-VL-8B runs on ScanRefer also provide the ablation and candidate analyses.
We select the direct-primary strategy using these five runs and apply it unchanged to every reported backbone on both benchmarks.
The results in Table~\ref{tab:selection-rules} and the inference costs are computed from the same runs.

\paragraph{ScanRefer evaluation.}
We follow the standard ScanRefer evaluation protocol, comparing axis-aligned 3D bounding boxes in ScanNet-aligned coordinates~\cite{daiScanNetRichlyAnnotated3D2017}.
Queries without a prediction are counted as incorrect.
Following SeqVLM and Z3D~\cite{linSeqVLMProposalGuidedMultiView2025,drozdovZ3DZeroShot3D2026}, we classify a query as Unique if no other object in the scene shares the target's NYU40 class, and as Multiple otherwise.
This definition yields 66 Unique and 184 Multiple queries in the 250-query subset; the reported MCM-VG and OTG results correspond to the same split.
The reported Unique and Multiple scores of VLM-Grounder, SPAZER, and IVSGround~\cite{xuVLMGrounderVLMAgent2024,jinSPAZERSpatialSemanticProgressive2025,chiangWhereLookMatters2026} correspond to a split of 47 Unique and 203 Multiple queries on the same subset.
These scores are therefore not directly comparable with those under our split, although Overall accuracy is unaffected.

\paragraph{Nr3D inputs and evaluation.}
For Nr3D~\cite{achlioptasReferIt3DNeuralListeners2020}, we use the scene's annotated instances as candidates, excluding walls, floors, and ceilings.
Annotation class labels are not provided to the model.
Instead, each candidate is assigned the class of the Mask3D prediction with which it shares the largest number of mesh vertices.
A prediction is correct if the selected instance matches the target; queries without a prediction are counted as incorrect.

\paragraph{Baseline configurations.}
Unless otherwise stated, baseline results follow the configurations reported by their respective sources.
IVSGround trains a Qwen3-VL-8B view selector on ScanRefer and Nr3D training queries and uses a frozen Qwen3-VL-32B reasoner~\cite{chiangWhereLookMatters2026}.
We report its published results on the VLM-Grounder subset.

We reproduce Z3D~\cite{drozdovZ3DZeroShot3D2026} on ScanRefer using its official code and released configuration, with Qwen3-VL-Thinking 2B, 4B, and 8B backbones.
Qwen3-VL-Thinking is available in six sizes: four dense models (2B, 4B, 8B, and 32B) and two mixture-of-experts models (30B-A3B and 235B-A22B)~\cite{baiQwen3VLTechnicalReport2025}.
Because the Z3D paper does not specify which backbone produced its reported ScanRefer result, we omit the parameter count for that row in Table~\ref{tab:main}.

For MCM-VG~\cite{yinMultipleConsistent2D3D2026}, the backbone listed in Table~\ref{tab:main} is its final reasoner, Doubao-Seed-1.6-vision.
The full pipeline also uses GPT-5 for query parsing and Gemini-3-pro for instance rectification.
Seed1.6 has 230B total parameters, with 23B activated per token~\cite{harnessRefSeed16Technical2025}.

The OTG results~\cite{xu2026help} use Top-3 views for Qwen3-VL-2B/4B, Top-6 for Qwen3-VL-8B/32B, Top-12 for GPT-5.6, and Top-24 for Gemini 3.8 Flash.
These are the reported results on the same ScanRefer evaluation subset; the Qwen3-VL values are those with views in chronological order (Table~6 of the OTG paper).
SeeGround and VoG report results on the full ScanRefer validation set~\cite{liSeeGroundSeeGround2025,liuViewonGraphZeroshot3D2025}.

TAB~\cite{wang-etal-2026-think} reports ScanRefer Overall Acc@0.25/Acc@0.50 of 71.6\%/61.6\% with Mask3D proposal refinement and Nr3D Overall accuracy of 68.0\%, using Qwen3-VL-32B for both benchmarks.
The paper states that these results use the original queries.
We examined the released result files (\texttt{results/scanref\_results.json} and \texttt{results/nr3d\_results.json}, repository commit \texttt{a0107ee}) and compared their query text with the original and refined queries in the accompanying data release (revision \texttt{cc30481}).
The result files reproduce the reported ScanRefer and Nr3D scores under the repository's scoring rules.
The original and refined query files differ for 54 ScanRefer and 60 Nr3D queries; in every such case, the result file contains the refined query text.
Because the query versions recorded in these files differ from the stated evaluation setting, we present TAB separately from the main comparison.

TDVR~\cite{duTDVRJointText2026} reports ScanRefer Overall Acc@0.25/Acc@0.50 of 70.85\%/64.06\%.
The paper does not identify its evaluation set; its Unique, Multiple, and Overall scores are consistent with the full validation set, which contains 3,503 Unique and 6,005 Multiple descriptions, and with no split of the 250-query subset.
Before grounding, its query disambiguation step constructs an observer-centric reference frame from a camera position and a look-at point, and adds to the query the directions of anchor objects relative to the target and the target's position among objects of the same category.
The paper does not specify the source of the camera position and look-at point or how the target is identified at this step.
It omits Nr3D on the grounds that the dataset ``does not provide camera pose information''.
Without this disambiguation step, TDVR reports Acc@0.50 of 40.59\%.
We therefore present TDVR separately from the main comparison.

\paragraph{Annotated viewpoints in ScanRefer.}
In addition to object descriptions, ScanRefer releases the viewpoint recorded when each description was annotated, including the camera position, rotation, and look-at point~\cite{chenScanRefer3DObject2020}.
Across the 9,508 validation descriptions, the annotated look-at point, transformed into the axis-aligned coordinate system of the ground-truth boxes, falls inside the target box in 9,323 cases (98.1\%) and within 0.5\,m of it in 99.4\% of cases.
Thus, the annotated viewpoint provides strong information about target location, beyond a reference frame for relational terms such as ``left'' and ``behind''.
Methods that use these annotations as input are not directly comparable with methods that use only the scan and description.
We therefore recommend explicitly reporting whether annotated viewpoints are used.
DASH does not use these annotations at any stage.

\paragraph{Reported model-scale comparisons.}
Table~\ref{tab:reported-vlm-capacity} summarizes reported grounding accuracy across VLM backbones and model sizes in existing systems.
SeeGround's Nr3D results follow its original validation protocol; the 250-query SeeGround result in Table~\ref{tab:nr3d} is taken from Z3D~\cite{drozdovZ3DZeroShot3D2026}.

\section{Additional results}
\label{app:additional-results}
\begin{table*}[tp]
\centering
\footnotesize
\setlength{\tabcolsep}{3pt}
\caption{Path, selection-baseline, and adjudication results, with the either-path oracle (\%). Values are means $\pm$ sample standard deviations over the runs of each backbone (Appendix~\ref{app:scope}).}
\label{tab:selection-rules}
\begin{tabular*}{\textwidth}{@{\extracolsep{\fill}}lrrrrrrrr@{}}
\toprule
& \multicolumn{5}{c}{Qwen3-VL} & \multicolumn{3}{c}{Qwen3.5} \\
\cmidrule(lr){2-6}\cmidrule(l){7-9}
Configuration & 2B & 4B & 8B & 30B-A3B & 32B & 4B & 9B & 27B \\
\midrule
\multicolumn{9}{l}{\textit{ScanRefer: Acc@0.25}} \\
Direct grounding & $48.5 \pm 3.7$ & $56.1 \pm 0.8$ & $54.2 \pm 1.6$ & $54.4$ & $58.8$ & $58.8 \pm 1.8$ & $50.1 \pm 2.3$ & $62.8 \pm 1.6$ \\
Instance grounding & $54.4 \pm 2.2$ & $59.3 \pm 1.4$ & $61.2 \pm 1.0$ & $61.6$ & $65.6$ & $61.7 \pm 0.5$ & $63.6 \pm 1.4$ & $66.7 \pm 0.8$ \\
Direct-first fallback & $50.0 \pm 3.9$ & $57.3 \pm 1.2$ & $55.3 \pm 1.4$ & $54.8$ & $58.8$ & $60.8 \pm 2.2$ & $62.7 \pm 0.6$ & $65.3 \pm 1.6$ \\
Instance-first fallback & $56.5 \pm 2.2$ & $59.9 \pm 1.0$ & $62.2 \pm 1.1$ & $62.4$ & $66.4$ & $64.0 \pm 0.8$ & $64.9 \pm 1.4$ & $67.3 \pm 0.8$ \\
Random (expected) & $53.3 \pm 1.0$ & $58.6 \pm 0.2$ & $58.7 \pm 1.0$ & $58.6$ & $62.6$ & $62.4 \pm 1.5$ & $63.8 \pm 1.0$ & $66.3 \pm 0.5$ \\
Instance-primary review & $59.1 \pm 1.0$ & $62.7 \pm 0.2$ & $64.2 \pm 1.5$ & $62.8$ & $66.8$ & $64.9 \pm 2.4$ & $66.4 \pm 2.0$ & $69.3 \pm 1.2$ \\
Symmetric selection & $58.7 \pm 0.9$ & $62.3 \pm 0.5$ & $63.8 \pm 1.8$ & $62.8$ & $68.4$ & $65.2 \pm 1.6$ & $66.3 \pm 1.7$ & $68.9 \pm 0.8$ \\
DASH (direct-primary) & $57.9 \pm 2.0$ & $62.5 \pm 1.2$ & $64.3 \pm 0.4$ & $63.6$ & $67.2$ & $65.3 \pm 1.2$ & $66.3 \pm 2.0$ & $69.5 \pm 0.6$ \\
Either-path oracle & $63.3 \pm 0.8$ & $68.3 \pm 0.6$ & $68.0 \pm 1.3$ & $67.6$ & $71.6$ & $68.8 \pm 2.2$ & $67.9 \pm 1.8$ & $72.1 \pm 0.6$ \\
\midrule
\multicolumn{9}{l}{\textit{ScanRefer: Acc@0.50}} \\
Direct grounding & $43.7 \pm 3.7$ & $50.0 \pm 0.4$ & $49.1 \pm 0.8$ & $50.0$ & $53.2$ & $53.3 \pm 1.8$ & $44.3 \pm 2.0$ & $56.3 \pm 1.2$ \\
Instance grounding & $48.4 \pm 2.0$ & $52.1 \pm 1.8$ & $54.7 \pm 1.0$ & $54.4$ & $58.4$ & $56.0 \pm 0.4$ & $57.3 \pm 1.5$ & $59.5 \pm 1.0$ \\
Direct-first fallback & $44.8 \pm 3.9$ & $51.2 \pm 0.8$ & $50.2 \pm 0.7$ & $50.0$ & $53.2$ & $54.8 \pm 2.1$ & $55.7 \pm 0.5$ & $58.5 \pm 1.2$ \\
Instance-first fallback & $50.5 \pm 2.1$ & $52.5 \pm 1.4$ & $55.6 \pm 1.1$ & $55.2$ & $59.2$ & $57.7 \pm 0.6$ & $58.5 \pm 1.2$ & $60.1 \pm 1.2$ \\
Random (expected) & $47.7 \pm 1.2$ & $51.9 \pm 0.3$ & $52.9 \pm 0.8$ & $52.6$ & $56.2$ & $56.3 \pm 1.3$ & $57.1 \pm 0.8$ & $59.3 \pm 0.4$ \\
Instance-primary review & $52.5 \pm 1.9$ & $55.1 \pm 0.5$ & $57.8 \pm 1.4$ & $56.4$ & $60.0$ & $58.7 \pm 2.0$ & $59.5 \pm 1.8$ & $61.7 \pm 1.2$ \\
Symmetric selection & $52.3 \pm 2.1$ & $54.9 \pm 0.2$ & $57.5 \pm 1.6$ & $56.4$ & $61.6$ & $58.8 \pm 1.4$ & $59.3 \pm 1.5$ & $61.6 \pm 0.4$ \\
DASH (direct-primary) & $51.5 \pm 1.9$ & $54.9 \pm 1.5$ & $58.2 \pm 0.8$ & $58.0$ & $60.4$ & $59.1 \pm 0.6$ & $59.3 \pm 1.8$ & $61.9 \pm 0.6$ \\
Either-path oracle & $56.7 \pm 1.2$ & $60.3 \pm 0.8$ & $61.3 \pm 1.1$ & $60.4$ & $64.4$ & $62.1 \pm 1.4$ & $60.9 \pm 1.6$ & $64.5 \pm 0.6$ \\
\midrule
\multicolumn{9}{l}{\textit{Nr3D: instance-selection accuracy}} \\
Direct grounding & $33.7 \pm 0.2$ & $45.3 \pm 2.7$ & $42.9 \pm 1.7$ & $52.4$ & $50.4$ & $45.9 \pm 0.6$ & $38.0 \pm 2.5$ & $56.5 \pm 0.2$ \\
Instance grounding & $51.9 \pm 1.0$ & $58.1 \pm 1.0$ & $55.6 \pm 1.2$ & $61.6$ & $63.6$ & $61.3 \pm 2.8$ & $62.5 \pm 0.5$ & $66.1 \pm 1.2$ \\
Direct-first fallback & $35.7 \pm 0.6$ & $48.3 \pm 2.7$ & $46.4 \pm 0.0$ & $54.0$ & $52.0$ & $51.5 \pm 1.3$ & $57.2 \pm 1.1$ & $60.5 \pm 0.2$ \\
Instance-first fallback & $52.4 \pm 1.1$ & $59.3 \pm 0.9$ & $57.5 \pm 0.8$ & $62.8$ & $64.4$ & $63.2 \pm 2.6$ & $64.0 \pm 1.2$ & $66.7 \pm 1.7$ \\
Random (expected) & $44.1 \pm 0.3$ & $53.8 \pm 1.6$ & $51.9 \pm 0.4$ & $58.4$ & $58.2$ & $57.3 \pm 1.9$ & $60.6 \pm 0.7$ & $63.6 \pm 0.9$ \\
Instance-primary review & $51.5 \pm 2.2$ & $60.1 \pm 0.6$ & $60.0 \pm 0.4$ & $63.6$ & $66.4$ & $64.1 \pm 2.2$ & $64.7 \pm 0.8$ & $70.4 \pm 1.1$ \\
Symmetric selection & $51.9 \pm 0.9$ & $61.2 \pm 1.4$ & $59.5 \pm 1.5$ & $63.2$ & $67.2$ & $63.1 \pm 2.1$ & $64.4 \pm 0.0$ & $69.3 \pm 1.6$ \\
DASH (direct-primary) & $51.5 \pm 1.0$ & $59.9 \pm 1.9$ & $59.9 \pm 1.2$ & $63.2$ & $67.2$ & $62.7 \pm 0.8$ & $64.5 \pm 0.6$ & $70.3 \pm 0.8$ \\
Either-path oracle & $59.9 \pm 1.0$ & $65.7 \pm 0.6$ & $64.5 \pm 1.9$ & $68.0$ & $71.2$ & $67.1 \pm 1.7$ & $67.3 \pm 0.8$ & $73.9 \pm 1.2$ \\
\bottomrule
\end{tabular*}
\par\smallskip
\begin{minipage}{\textwidth}
\footnotesize
\textit{Notes.} A first-path fallback rule uses the other path only if the preferred path returns no answer. Random selection gives the analytical expectation of choosing either answer with equal probability when both are valid, returning the sole valid answer otherwise. Only the three adjudication strategies add VLM selection calls. The either-path oracle counts a query as correct whenever either path is correct; it requires ground truth and is a diagnostic upper bound. FP8 checkpoints are used for 32B and 27B.
\end{minipage}
\end{table*}

\paragraph{Inference cost.}
Table~\ref{tab:costs} reports the numbers of calls and tokens for each grounding path and the adjudication stage, together with wall-clock time per run.

\paragraph{Paths, selection baselines, and adjudication strategies.}
Table~\ref{tab:selection-rules} reports, for each backbone on ScanRefer and Nr3D, the two grounding paths, three selection baselines (direct-first fallback, instance-first fallback, and random selection in expectation), the three adjudication strategies, and the either-path oracle, all computed from the same pair of path predictions.
Across model sizes from 4B to 32B, DASH outperforms instance grounding on both benchmarks.

\begin{table*}[tp]
\centering
\footnotesize
\caption{Path, selection-baseline, and adjudication results beyond the 250-query subset (\%). (a) Qwen3-VL-8B on 2,000 additional ScanRefer queries (480 Unique; 1,520 Multiple). (b) Qwen3.5-4B on the full validation set of 9,508 queries (2,297 Unique; 7,211 Multiple). The grounding paths, selection baselines, and adjudication strategies follow Table~\ref{tab:selection-rules}. In (a), SeeGround uses Qwen2-VL-72B; its released predictions are scored with our evaluator, and four queries without predictions are counted as failures. In (b), the rows below the either-path oracle are published full-validation results of ZSVG3D, CSVG, SeeGround, VoG, and Z3D. ZSVG3D and CSVG use LLM-based reasoning; ZSVG3D does not state the LLM used for this result, and CSVG uses Mask3D proposals. SeeGround's released predictions follow our Unique/Multiple split, and the reported scores of the other methods are consistent with it, except CSVG's, which correspond to a split of 3,503 Unique and 6,005 Multiple queries and are omitted. SeeGround's Qwen2-VL-2B result is reported by VoG. Z3D's result comes from its main ScanRefer evaluation with Mask3D proposals, which the authors distinguish from their 250-query protocol.}
\label{tab:scanrefer-additional}
\begin{tabular*}{\textwidth}{@{\extracolsep{\fill}}lrrrrrr@{}}
\toprule
& \multicolumn{2}{c}{Unique} & \multicolumn{2}{c}{Multiple} & \multicolumn{2}{c}{Overall} \\
\cmidrule(lr){2-3}\cmidrule(lr){4-5}\cmidrule(l){6-7}
Configuration & Acc@0.25 & Acc@0.50 & Acc@0.25 & Acc@0.50 & Acc@0.25 & Acc@0.50 \\
\midrule
\multicolumn{7}{@{}l}{\textbf{(a) 2,000 additional queries, Qwen3-VL-8B}} \\
\midrule
Direct grounding & 75.21 & 66.88 & 45.00 & 40.92 & 52.25 & 47.15 \\
Instance grounding & 83.33 & 74.38 & 50.99 & 45.72 & 58.75 & 52.60 \\
\midrule
Direct-first fallback & 76.88 & 68.54 & 46.38 & 42.11 & 53.70 & 48.45 \\
Instance-first fallback & 83.75 & 74.58 & 53.03 & 47.50 & 60.40 & 54.00 \\
Random (expected) & 80.31 & 71.56 & 49.70 & 44.80 & 57.05 & 51.23 \\
\midrule
Instance-primary review & 85.21 & 76.25 & 53.88 & 48.55 & 61.40 & 55.20 \\
Symmetric selection & 84.38 & 74.79 & 54.08 & 48.95 & 61.35 & 55.15 \\
\textbf{DASH (direct-primary)} & 84.79 & 75.42 & 54.14 & 49.01 & 61.50 & 55.35 \\
\midrule
Either-path oracle & 86.46 & 77.08 & 59.87 & 54.08 & 66.25 & 59.60 \\
\midrule
SeeGround~\cite{liSeeGroundSeeGround2025} & 72.71 & 65.00 & 35.39 & 31.71 & 44.35 & 39.70 \\
\midrule[\heavyrulewidth]
\addlinespace[0.6em]
\multicolumn{7}{@{}l}{\textbf{(b) Full validation set (9,508 queries), Qwen3.5-4B}} \\
\midrule
Direct grounding & 77.84 & 70.40 & 47.65 & 42.53 & 54.94 & 49.26 \\
Instance grounding & 83.37 & 75.79 & 53.58 & 47.93 & 60.78 & 54.66 \\
\midrule
Direct-first fallback & 81.67 & 73.92 & 50.34 & 44.83 & 57.91 & 51.86 \\
Instance-first fallback & 84.98 & 77.27 & 55.30 & 49.38 & 62.47 & 56.12 \\
Random (expected) & 83.33 & 75.60 & 52.82 & 47.11 & 60.19 & 53.99 \\
\midrule
Instance-primary review & 87.07 & 79.28 & 56.36 & 50.34 & 63.78 & 57.33 \\
Symmetric selection & 86.50 & 78.58 & 56.23 & 50.26 & 63.55 & 57.10 \\
\textbf{DASH (direct-primary)} & 86.68 & 78.84 & 56.33 & 50.26 & 63.66 & 57.16 \\
\midrule
Either-path oracle & 88.59 & 80.54 & 60.50 & 54.14 & 67.29 & 60.52 \\
\midrule
ZSVG3D~\cite{yuanVisualProgrammingZeroshot2024} & 63.8 & 58.4 & 27.7 & 24.6 & 36.4 & 32.7 \\
CSVG (Mistral-Large-2407)~\cite{yuanSolvingZeroShot3D2025} & -- & -- & -- & -- & 49.6 & 39.8 \\
SeeGround (Qwen2-VL-2B)~\cite{liSeeGroundSeeGround2025} & 59.9 & 55.0 & 20.7 & 18.4 & 30.2 & 27.2 \\
SeeGround (Qwen2-VL-72B)~\cite{liSeeGroundSeeGround2025} & 75.7 & 68.9 & 34.0 & 30.0 & 44.1 & 39.4 \\
VoG (Qwen2-VL-2B)~\cite{liuViewonGraphZeroshot3D2025} & 69.1 & 63.1 & 25.3 & 21.9 & 35.9 & 31.9 \\
VoG (Qwen2-VL-72B)~\cite{liuViewonGraphZeroshot3D2025} & 78.6 & 71.5 & 34.0 & 30.4 & 44.8 & 40.3 \\
Z3D (Qwen3-VL)~\cite{drozdovZ3DZeroShot3D2026} & 82.3 & 74.8 & 51.5 & 45.7 & 58.9 & 52.7 \\
\bottomrule
\end{tabular*}
\end{table*}

\paragraph{Additional ScanRefer queries.}
We uniformly sample 2,000 queries from the 9,258 ScanRefer validation queries outside the original 250-query subset.
None of these additional queries was used to select the adjudication strategy.
Table~\ref{tab:scanrefer-additional}(a) reports the Qwen3-VL-8B results on this sample.
DASH improves on instance-first fallback by 1.10 and 1.35 percentage points in Acc@0.25 and Acc@0.50, respectively.
On the same queries, the released Qwen2-VL-72B predictions from SeeGround achieve 44.35/39.70 in Acc@0.25/Acc@0.50.

\paragraph{Full validation set.}
We further evaluate Qwen3.5-4B on the complete ScanRefer validation set of 9,508 queries, comprising the 250-query subset, the 2,000 additional queries, and the remaining 7,258 queries.
Each query is run once with seed 0.
The remaining 7,258 queries use a single configuration, with execution resumed after interruptions.
The full validation set includes the 250 queries used to select the adjudication strategy with Qwen3-VL-8B.
Table~\ref{tab:scanrefer-additional}(b) presents the results, using the Unique and Multiple definitions in Appendix~\ref{app:scope}.
DASH achieves 63.66\%/57.16\% Acc@0.25/Acc@0.50, outperforming instance grounding (60.78\%/54.66\%) and instance-first fallback (62.47\%/56.12\%).
The three adjudication strategies perform similarly, differing by at most 0.23 percentage points.
For comparison, the table also includes published full-validation results of ZSVG3D, CSVG, SeeGround and VoG (with Qwen2-VL-2B and 72B), and Z3D~\cite{yuanVisualProgrammingZeroshot2024,yuanSolvingZeroShot3D2025,liSeeGroundSeeGround2025,liuViewonGraphZeroshot3D2025,drozdovZ3DZeroShot3D2026}.

\begin{figure*}[t]
\centering
\includegraphics[width=0.9\textwidth]{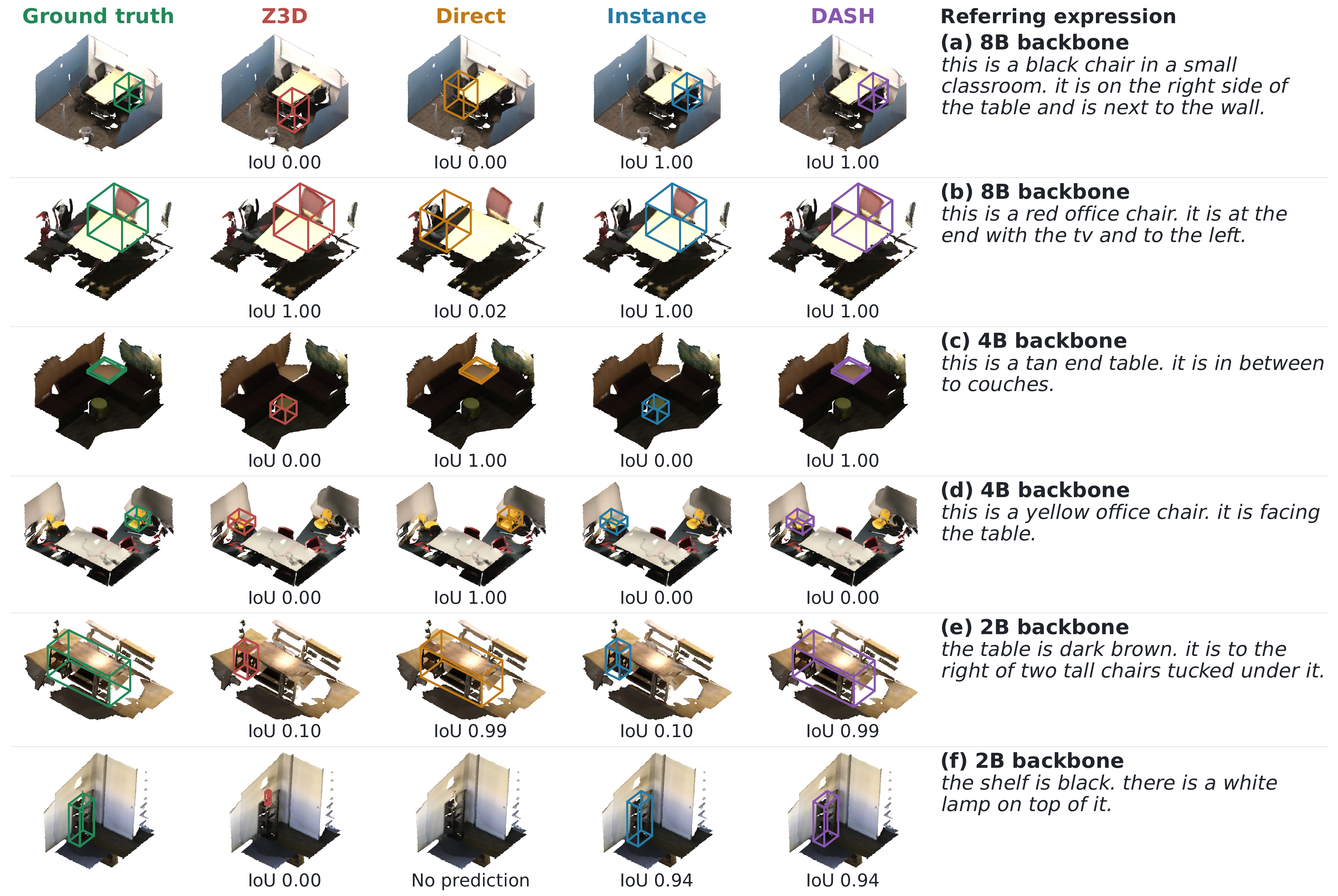}
\caption{\textbf{Qualitative results on ScanRefer (all six cases).}
Boxes are overlaid on axis-aligned ScanNet meshes; values are 3D IoU.
All methods use Qwen3-VL Thinking backbones: 8B in (a,b), 4B in (c,d), and 2B in (e,f).
Cases (a), (c), and (e) also appear in Figure~\ref{fig:qualitative}.
Z3D results are reproduced using its official implementation.
``No prediction'' indicates a null output.}
\label{fig:qualitative-full}
\end{figure*}

\paragraph{Qualitative cases.}
Figure~\ref{fig:qualitative-full} shows all six ScanRefer cases from which the examples in Figure~\ref{fig:qualitative} are drawn, two per Qwen3-VL backbone.
Case (d) is an adjudication failure: the correct direct hypothesis is replaced by the instance hypothesis.

\section{DASH implementation details}
\label{app:method}
This section gives the geometric processing, evidence construction, and decision rules used by DASH.

\subsection{Shared inputs and object memory}
\paragraph{Images.}
Every 30th frame of a scan forms the image set of the scene.
PE-Core-bigG-14-448~\cite{bolyaPerceptionEncoderBest2025} ranks these images by their similarity to the description.
The instance path uses the six highest-ranked images.
The direct path uses the three highest-ranked images for Qwen3-VL-2B/4B and Qwen3.5-4B and all six for the other backbones.

\paragraph{Object memory.}
On ScanRefer, the objects are the Mask3D~\cite{schultMask3DMaskTransformer2023} instances with confidence at least $0.2$; on Nr3D, they are the annotated instances with predicted categories (Appendix~\ref{app:scope}).
The ranked image list of each object is built once per scene.
The 3D points of the object are projected into every image of the scene.
A point counts as visible in an image when its depth agrees with the depth map, within $0.03$\,m in front of the observed surface and $0.07$\,m behind it, and an image is kept only if at least 20 points are visible.
The kept images are ranked by $s = r\,\log(1+n)\,\sqrt{a}$, where $n$ is the number of visible points, $r$ the fraction of the object's points that are visible, and $a$ the fraction of the image covered by the object's 2D box, so that images showing a larger fraction of the object at a larger size come first.

\subsection{Grounding paths}
\paragraph{Direct path.}
The direct path follows OTG~\cite{xu2026help}.
In one call, the VLM receives the description and the retrieved images.
It returns the image in which the target is most clearly visible, a 2D box around the target in that image, the category name of the target, such as ``chair'', and a one-sentence reason.
The reason is passed to hypothesis adjudication as the direct path's assessment.

SAM~3~\cite{carionSAM3Segment2025} is run on the selected image with the category name as its text prompt and returns a mask for every object of that category in the image.
The mask with the largest pixel IoU with the VLM box is kept.
If no mask overlaps the box, SAM~3 is prompted with the box instead and its first mask is kept.
If it returns no mask, the direct path gives no answer.

Pixels within 5 pixels of the mask boundary are removed, as are pixels whose depth differs from the mask's median depth by more than $0.08$\,m or three times the median absolute deviation, whichever is larger; the remaining pixels are lifted to 3D with the depth map and camera pose.
The lifted points are averaged in $0.02$\,m voxels; fewer than 32 points give no answer.
The points are compared with every object in object memory by voxel IoU at $0.05$\,m resolution.
The object with the highest nonzero IoU is the direct hypothesis; if no object overlaps, the direct hypothesis is the box of the lifted points.

\paragraph{Instance path: candidates.}
Following Z3D~\cite{drozdovZ3DZeroShot3D2026}, the VLM scores each of the six retrieved images separately for how well it shows the described target, on a scale from 0 to 10 in steps of 2.
The highest-scoring image is always kept, and the next two are kept only if their scores are at least 6.

For each kept image, SAM3-Agent receives the image and the full description and returns a mask of the target, using at most 20 VLM calls.
The mask is lifted to 3D with the depth map and, as in Z3D, each lifted point is assigned to its nearest scene point; the mask is matched to the object whose points have the highest nonzero IoU with the assigned scene points.

Each matched object becomes one candidate, however many images match it.
A mask that matches no object becomes a candidate with the box of its lifted points; two such candidates are merged when their boxes have a 3D IoU above $0.5$, and the merged candidate takes the box of their combined points.

\subsection{Condition-by-condition comparison}
\paragraph{Images shown for each candidate.}
A candidate matched to an object is shown in up to three of the highest-ranked images of that object in object memory.
A candidate from an unmatched mask is not in object memory; it is shown in the image it was segmented in, followed by up to two other images found by projecting its lifted points in the same way.
In each image the candidate's box is drawn in red, and the images of one candidate are placed side by side with the candidate ID.

\paragraph{Candidate labels and comparison.}
Each candidate is shown with its ID and two labels: the last noun phrase with which SAM3-Agent segmented it, and, for a candidate matched to an object, the category of that object in object memory.
This category is the Mask3D category on ScanRefer and the assigned category on Nr3D (Appendix~\ref{app:scope}).

With no candidate, the instance path gives no answer; with a single candidate, it returns that candidate without a VLM call.
With several candidates, one VLM call marks every condition of the description for every candidate, citing the image it relied on, and then selects one candidate.
If the response is incomplete or selects none of the candidates, the instance path gives no answer.

\subsection{Hypothesis adjudication}
\paragraph{When adjudication runs.}
If only one path gives an answer, DASH returns it; if neither does, DASH gives no answer.
If both paths return the same object, DASH returns it.
Adjudication runs when the two paths return different objects and the direct hypothesis is an object in object memory.
Otherwise, DASH returns the instance hypothesis.

\paragraph{What the VLM receives.}
Each hypothesis is shown in its highest-ranked image, with the boxes and IDs of both hypotheses drawn where they are visible.
The VLM also receives the description and, for each hypothesis, its ID, its two labels, and a short summary of its path's assessment: for the direct path, the reason given at localization; for the instance path, the conditions it checked for the selected candidate and those it could not resolve, or an empty summary when it had a single candidate and made no comparison.

\paragraph{Decision.}
In direct-primary review, the direct hypothesis is presented first as the primary answer and the instance hypothesis second as the challenger.
DASH switches to the instance hypothesis only when the VLM explicitly decides to switch, and keeps the direct hypothesis otherwise, including when the response is invalid.
Instance-primary review exchanges the two roles.
Symmetric selection presents the two hypotheses without roles and asks the VLM to select one; an invalid response keeps the instance hypothesis.

\section{Hypothesis complementarity and adjudication outcomes}
\label{app:five-seed-candidate-coverage}
\begin{table*}[t]
\centering
\small
\caption{Complementary hypotheses on ScanRefer (Acc@0.50) and Nr3D. The queries are grouped by which grounding paths answer them correctly. DASH answers correctly every query that both paths answer correctly and none that neither path does. In the first two blocks, counts are means per run over the 250 queries (five runs for Qwen3-VL-8B on ScanRefer, three otherwise). The last two blocks give the counts on the 2,000 additional ScanRefer queries and on the full validation set, as in Table~\ref{tab:scanrefer-additional}.}
\label{tab:complementarity}
\setlength{\tabcolsep}{2.85pt}
\newcommand{\hd}[1]{\begin{tabular}[b]{@{}c@{}}#1\end{tabular}}
\begin{tabular}{@{}lcccccccccc@{}}
\toprule
& \hd{Both paths\\correct} & \multicolumn{2}{c}{\hd{Only the direct\\path correct}} & \multicolumn{2}{c}{\hd{Only the instance\\path correct}} & \multicolumn{2}{c}{\hd{Neither path\\correct}} & \multicolumn{3}{c}{\hd{Exactly one\\path correct}} \\
\cmidrule(lr){2-2}\cmidrule(lr){3-4}\cmidrule(lr){5-6}\cmidrule(lr){7-8}\cmidrule(l){9-11}
Backbone & \hd{Number of\\queries} & \hd{Number of\\queries} & \hd{Of these,\\DASH\\correct} & \hd{Number of\\queries} & \hd{Of these,\\DASH\\correct} & \hd{Number of\\queries} & \hd{Share of\\all\\queries (\%)} & \hd{Number of\\queries} & \hd{Of these,\\instance\\grounding\\correct (\%)} & \hd{Of these,\\DASH\\correct (\%)} \\
\midrule
\multicolumn{11}{@{}l}{\textit{ScanRefer (Acc@0.50)}} \\
Qwen3-VL-2B & 88.7 & 20.7 & 16.3 & 32.3 & 23.7 & 108.3 & 43.3 & 53.0 & 61.0 & 75.5 \\
Qwen3-VL-4B & 104.7 & 20.3 & 15.0 & 25.7 & 17.7 & 99.3 & 39.7 & 46.0 & 55.8 & 71.0 \\
Qwen3-VL-8B & 106.4 & 16.4 & 13.8 & 30.4 & 25.2 & 96.8 & 38.7 & 46.8 & 65.0 & 83.3 \\
Qwen3.5-4B & 118.0 & 15.3 & 12.0 & 22.0 & 17.7 & 94.7 & 37.9 & 37.3 & 58.9 & 79.5 \\
Qwen3.5-9B & 101.7 & 9.0 & 8.0 & 41.7 & 38.7 & 97.7 & 39.1 & 50.7 & 82.2 & 92.1 \\
Qwen3.5-27B & 128.0 & 12.7 & 8.7 & 20.7 & 18.0 & 88.7 & 35.5 & 33.3 & 62.0 & 80.0 \\
\midrule
\multicolumn{11}{@{}l}{\textit{Nr3D}} \\
Qwen3-VL-2B & 64.3 & 20.0 & 15.7 & 65.3 & 48.7 & 100.3 & 40.1 & 85.3 & 76.6 & 75.4 \\
Qwen3-VL-4B & 94.3 & 19.0 & 15.0 & 51.0 & 40.3 & 85.7 & 34.3 & 70.0 & 72.9 & 79.0 \\
Qwen3-VL-8B & 85.0 & 22.3 & 18.7 & 54.0 & 46.0 & 88.7 & 35.5 & 76.3 & 70.7 & 84.7 \\
Qwen3.5-4B & 100.3 & 14.3 & 12.7 & 53.0 & 43.7 & 82.3 & 32.9 & 67.3 & 78.7 & 83.7 \\
Qwen3.5-9B & 83.0 & 12.0 & 8.7 & 73.3 & 69.7 & 81.7 & 32.7 & 85.3 & 85.9 & 91.8 \\
Qwen3.5-27B & 122.0 & 19.3 & 15.7 & 43.3 & 38.0 & 65.3 & 26.1 & 62.7 & 69.1 & 85.6 \\
\midrule
\multicolumn{11}{@{}l}{\textit{ScanRefer, 2,000 additional queries (Acc@0.50)}} \\
Qwen3-VL-8B & 803 & 140 & 113 & 249 & 191 & 808 & 40.4 & 389 & 64.0 & 78.1 \\
\midrule
\multicolumn{11}{@{}l}{\textit{ScanRefer, full validation set of 9,508 queries (Acc@0.50)}} \\
Qwen3.5-4B & 4,127 & 557 & 436 & 1,070 & 872 & 3,754 & 39.5 & 1,627 & 65.8 & 80.4 \\
\bottomrule
\end{tabular}
\end{table*}

\paragraph{Hypothesis complementarity.}
Table~\ref{tab:path-oracle} reports ScanRefer Acc@0.50 and Nr3D accuracy for instance grounding, DASH, and the either-path oracle over all 250 queries.
Table~\ref{tab:complementarity} provides the underlying counts for each of the six repeated backbones on ScanRefer and Nr3D.
It partitions the queries into four groups according to whether both paths, only the direct path, only the instance path, or neither path answers correctly.
Instance grounding is correct on the first and third groups, whereas the either-path oracle is correct on all but the fourth.
For Qwen3-VL-8B on ScanRefer, Table~\ref{tab:preliminary-repairs} further breaks down the queries that only the direct path answers correctly by candidate coverage and selection outcome.
On Nr3D, DASH with Qwen3-VL-4B and 8B recovers 15.0 and 18.7 direct-only correct hypotheses per run, respectively, while losing 10.7 and 8.0 correct instance hypotheses.
The resulting net gains are 1.7 and 4.3 percentage points.

\paragraph{Choosing between complementary hypotheses.}
The last three columns of Table~\ref{tab:complementarity} restrict the analysis to queries on which exactly one path is correct.
For Qwen3-VL-8B on ScanRefer, there are 46.8 such queries per run on average.
Instance grounding answers 65.0\% of them correctly, compared with 83.3\% for DASH.
DASH answers a higher fraction of these queries correctly than instance grounding in 11 of the 12 backbone--benchmark pairs.
The exception is Qwen3-VL-2B on Nr3D (75.4\% versus 76.6\%).
The last two rows of Table~\ref{tab:complementarity} give the counts beyond the 250-query subset: on the full validation set with Qwen3.5-4B, exactly one path is correct on 1,627 queries, of which instance grounding answers 65.8\% correctly and DASH 80.4\%.

\begin{figure*}[tp]
\centering
\begin{minipage}{\textwidth}
\begin{lstlisting}[firstline=1,lastline=11]
You ground a referring expression to one of the supplied predicted candidate instances using the complete provided images.
Each candidate has an opaque ID and an image containing up to three full-scene views with red boxes. Predictions and projections can be wrong. All candidates must remain available for comparison. No previous grounding answer is supplied.
Each candidate carries two labels: sam3_label is the text phrase SAM3 was prompted with to produce that candidate's mask, and mask3d_category is the Mask3D category of the matched proposal (null when the candidate is unmatched lifted geometry). Neither is a verified object identity.

An observation record may also be provided. It is a frozen earlier model output, not ground truth. Verify its claims against the same original images. A validation warning or unavailable observation is a reason to rely on the images, not to invent evidence.

1. Identify the target phrase separately from anchor objects mentioned in the expression.
2. Enumerate the expression's category, attribute and relationship constraints using exact text spans from the original expression. Do not add, remove or replace constraints to justify a preferred candidate. Include the complete expression in your assessment, not only one shared attribute.
3. For EVERY constraint compare EVERY candidate as supported, contradicted or unknown. Cite supplied image references, and displayed frame numbers when relevant. Unknown is not contradicted. A candidate's absence from one view does not establish it is absent from the scene.
4. For directional descriptions state what reference frame would be needed. A ScanNet image's left/right is not automatically the speaker's left/right. Do not substitute an arbitrary viewing direction for an unknown speaker viewpoint, an object's front, or geographic north. Keep unverifiable directional constraints unknown.
5. Select one best candidate from the fixed set by comparing the full expression and visible evidence. If evidence cannot distinguish candidates, still make one forced choice and list the unresolved constraints. Do not create a new candidate or return an earlier system's answer.
\end{lstlisting}
\end{minipage}
\caption{Condition-by-condition comparison system prompt: instructions.}
\label{fig:condition-prompt}
\end{figure*}

\begin{figure*}[tp]
\centering
\begin{minipage}{\textwidth}
\begin{lstlisting}[firstline=13]
Return exactly one JSON object:
{
  "target_phrase": "exact phrase from the expression",
  "constraints": [
    {
      "constraint_id": "c1",
      "query_span": "exact text span from the expression",
      "kind": "category, attribute, relation, or direction",
      "reference_frame": "not_applicable, unknown, or an explicit reference hypothesis",
      "checks": [
        {
          "candidate_id": "supplied ID",
          "status": "supported, contradicted, or unknown",
          "evidence": [{"image_ref": "supplied image reference", "frame_id": null}],
          "observation": "brief observable evidence or missing information"
        }
      ]
    }
  ],
  "selected_candidate_id": "one supplied ID",
  "unresolved_constraints": ["short descriptions of ambiguity or missing evidence"]
}
There must be a check for every candidate under each constraint. Do not provide a long reasoning narrative or text outside JSON.
\end{lstlisting}
\end{minipage}
\caption{Condition-by-condition comparison system prompt: response format and output instruction (continued).}
\label{fig:condition-schema}
\end{figure*}

\begin{figure*}[tp]
\centering
\begin{minipage}{\textwidth}
\begin{lstlisting}[emptylines=0]
You verify two candidate answers to a 3D grounding query using the attached images.

PRIMARY is the direct-localization answer.
CHALLENGER is the instance-path answer.

The PRIMARY image is attached first and the CHALLENGER image second. Identify each candidate by its ID; a view label printed inside an image is an earlier panel name, not the attachment order. Either image may show both candidates.

Each answer includes a brief earlier assessment. These assessments may be wrong. Check them against the images rather than accepting them as facts.

Compare both candidates against the complete referring expression. Focus on the condition that distinguishes them. Each candidate's sam3_label is the phrase SAM3 was prompted with to produce its mask and mask3d_category is the matched Mask3D category (none for lifted geometry); these labels and the boxes may be inaccurate. Do not assume that image-left/right or near/far matches the query’s reference frame without supporting evidence.

Keep PRIMARY unless visible evidence clearly shows that CHALLENGER better matches the description. If the decisive condition cannot be verified, keep PRIMARY.

Return one JSON object:
{
  "decision": "KEEP_PRIMARY or SWITCH_TO_CHALLENGER",
  "confidence": 0.0,
  "reason": "One short sentence describing the decisive visual evidence or missing information."
}
\end{lstlisting}
\end{minipage}
\caption{Direct-primary review system prompt.}
\label{fig:review-prompt}
\end{figure*}

\section{Core prompting instructions}
\label{app:prompts}
This section reproduces the two system prompt templates.

\subsection{Condition-by-condition comparison}
The user message contains the description, candidate IDs, predicted labels, and one image strip per candidate, including image references and displayed frame IDs.
No observation record is provided in our experiments.
Figures~\ref{fig:condition-prompt} and~\ref{fig:condition-schema} show the system instructions and required response format.

\subsection{Direct-primary review}
The user message contains the description and, for each hypothesis, its ID, predicted labels, saved assessment, and scene image.
The direct hypothesis is presented first as \texttt{PRIMARY}, followed by the instance hypothesis as \texttt{CHALLENGER}.
Figure~\ref{fig:review-prompt} reproduces the system prompt template.

\end{document}